\documentclass[preprint,12pt,3p,nopreprintline]{elsarticle}

\usepackage[T1]{fontenc}
\usepackage{lmodern}
\usepackage{microtype}
\usepackage{graphicx}
\usepackage{subcaption}
\usepackage{amsmath,amssymb}
\usepackage{amsthm}
\usepackage{pifont}
\usepackage{multirow}
\usepackage{booktabs}
\usepackage{xcolor}
\usepackage[section]{placeins}
\usepackage[colorlinks=true,allcolors=blue]{hyperref}

\newcommand{\xmark}{\ding{55}}
\newtheorem{proposition}{Proposition}

\begin{document}

\begin{frontmatter}
\title{QDTer: A quantized distilled ternary decomposition for onboard object detection on Nano-UAVs}

\author[cair]{Phu-Truong Le\fnref{equal}}
\ead{truong.lp@vinuni.edu.vn}
\author[cair]{Thinh D. Le\fnref{equal}}
\ead{thinh.ld@vinuni.edu.vn}
\author[cair]{Long T. Nguyen}
\ead{26long.nt@vinuni.edu.vn}
\author[cair]{Khang C.D. Nguyen}
\ead{26khang.ncd@vinuni.edu.vn}
\author[hcmus]{Binh T. Nguyen}
\ead{ngtbinh@hcmus.edu.vn}
\author[MaxPlanck]{Duy M. H. Nguyen}
\ead{hong01@dfki.de}
\author[cecs]{Duong M. Phung}
\ead{duong.pm@vinuni.edu.vn}
\author[cair,cecs]{H. Nguyen-Xuan\corref{cor}}
\ead{hung.nx2@vinuni.edu.vn}
\cortext[cor]{Corresponding author}
\fntext[equal]{These authors contributed equally to this work as co-first authors.}
\address[cair]{Center for AI Research, VinUniversity, Ho Chi Minh City, Vietnam}
\address[hcmus]{Faculty of Mathematics \& Computer Science, VNU-HCM University of Science, Ho Chi Minh City, Vietnam}
\address[MaxPlanck]{Max Planck Research School for Intelligent Systems, Germany}
\address[cecs]{College of Engineering and Computer Science, VinUniversity, Hanoi, Vietnam}

\begin{abstract}
\small
Nano unmanned aerial vehicles (UAVs) are increasingly deployed in confined spaces and environments shared with humans, but their strict size, weight and power constraints require perception workloads to run on lightweight companion single-board computers. Under these constraints, even nano variants of YOLO can strain memory and latency budgets, while compressing such models to extremely low precision without prohibitive accuracy loss remains challenging. To address this problem, we propose a Quantized Distilled Ternary Decomposition (QDTer) approach, which applies a mixed-precision scheme. QDTer compresses most convolutional kernels to ternary precision and leaves a few precision-sensitive layers, such as pointwise and DFL layers, at full precision. It factorizes each eligible convolutional kernel into a single separable pair of ternary factors: one captures the kernel-width dimension, while the other captures all remaining dimensions. Both factors are modulated by a per-output-channel scaling vector and optimized using a straight-through estimator, which avoids the matrix inversion and fragile Hessian-based coefficient estimation required by Binary Quadratic Quantization (BQQ). To mitigate the accuracy loss caused by ternarization, a relational feature-distillation stage transfers the channel-correlation structure of a frozen full-precision teacher. At deployment, a reconstruction-free separable inference engine executes each decomposed layer as two sequential ternary convolutions, eliminating the need to materialize dense kernels. Experiments on the nano variants of YOLOv8, YOLOv11 and YOLOv12 show that QDTer reduces serialized model size by up to $49\%$ for YOLOv8n and achieves up to $2.16\times$ the single-thread CPU throughput, with an explicit trade-off between accuracy and resource footprint. We complete the evaluation with an end-to-end deployment on a custom-built nano-UAV equipped with a Raspberry~Pi~5 companion computer. In this setting, the QDTer-compressed nano detectors reduce peak RAM usage and remain deployable when restricted to a single CPU core. These results demonstrate that QDTer provides a practical path for deploying low-bit object detectors on resource-constrained nano-UAVs while preserving computational headroom for other onboard autonomy functions.

\end{abstract}


\enlargethispage{2\baselineskip}

\end{frontmatter}

\setlength{\parskip}{0.5em plus 0.1em minus 0.1em}

\section{Introduction}

Object detection is a fundamental computer-vision task that underpins a wide range of real-world systems. Single-stage detectors in the YOLO family have become the de facto choice for real-time applications because of their favourable accuracy-speed trade-off. A particularly demanding deployment scenario is perception on nano-class unmanned aerial vehicles (UAVs). These platforms are attractive precisely because they are small enough to operate indoors, near people or in otherwise confined spaces where larger airframes are unsafe or impractical~\cite{su2026aiwing,lamberti2024distilling}. The same mass and power limits, however, typically remove dedicated AI accelerators from the bill of materials. Continuous cloud offloading is also unattractive here, because links drop at range or indoors, round-trip latency breaks closed-loop behaviour and shipping raw video raises bandwidth and privacy costs. The practical question is whether a compressed detector can sustain onboard detection under the memory and CPU budget of such a companion board, while still coping with the difficulties of aerial imagery. Targets are often small and carry few semantic pixels and scenes are frequently occluded~\cite{wang2026dualdomain}. Thermal-infrared feeds are an especially hard case, with low contrast and no colour cues~\cite{suo2023hit}. Meeting usable latency and memory limits on resource-limited hardware, without a large drop in detection accuracy, remains an open challenge.

Edge deployment leaves little room for over-parameterized detectors: memory traffic, latency and energy must fit a companion CPU. Quantization is a standard response, reducing weights and activations from FP32 to formats such as FP16, INT8 or ternary and is commonly pursued as post-training quantization (PTQ) or quantization-aware training (QAT). PTQ is fast to deploy but degrades sharply at very low bit-widths; QAT recovers more accuracy at the cost of labelled retraining. Ternary weights are attractive because the zero state acts as a built-in sparsity mask, yet extreme low-bit grids are hard on compact YOLO detectors whose regression heads span very different dynamic ranges. Recent integer-arithmetic-only schemes have mitigated the efficiency-accuracy trade-off for INT8 object detection~\cite{song2025speed}, but ternary precision remains comparatively underexplored. Complementary low-rank factorization often retains continuous factors and rematerializes dense kernels at inference, which limits the benefit on memory-bounded companion computers. Knowledge distillation can recover accuracy after compression, but pointwise feature matching is too restrictive for heavily quantized students whose discrete decision boundaries cannot reproduce the teacher's continuous activations.

These observations leave a single systems gap: a ternary YOLO detector that can be stored and executed on a memory-bounded UAV companion computer without rebuilding dense kernels at inference. We address this gap with Quantized Distilled Ternary Decomposition (QDTer). The approach is specified in Section~\ref{sec:method}, after the literature that motivates its three design choices. The empirical protocol follows in Section~\ref{sec:experiments}. We evaluate the nano operating point of the YOLOv8, YOLOv11 and YOLOv12 families on HIT-UAV under CPU inference and close the loop on a custom sub-250\,g nano-UAV with a Raspberry~Pi~5 companion computer and an InfiRay P2 Pro thermal camera, covering labelled test-set inference and real-time in-flight inference. Larger L/X scales, VisDrone and PTQ baselines are deferred to the appendix.

\section{Related work}

\subsection{Neural network quantization}
Quantization lowers the numerical precision of weights and activations to reduce memory and computation and is commonly grouped into post-training quantization (PTQ) and quantization-aware training (QAT)~\cite{gholami2022survey}. PTQ calibrates scaling and clipping parameters on a small unlabelled set without retraining. Adaptive rounding (AdaRound) \cite{nagel2020up} and block reconstruction (BRECQ) \cite{li2021brecq} substantially improve low-bit reconstruction quality and a later unified treatment of block reconstruction with activation perturbation reports uniform PTQ down to two bits \cite{gong2025pushing}. A complementary line removes the
calibration set entirely and compensates the error of an aggressively quantized layer by
reconstructing the next layer at higher precision, recovering accuracy without data or
fine-tuning \cite{chen2023data}. As the bit-width falls into the sub-4-bit regime, however, fixed-grid PTQ becomes brittle because of the limited capacity of the quantization lattice, which motivates QAT. QAT models the rounding operation inside the training loop through the straight-through estimator (STE), but STE-based updates are known to cause weight oscillation and numerical instability under aggressive low-bit constraints, where parameters repeatedly cross decision boundaries. These observations motivate the stabilized, end-to-end STE formulation used in our method, in which block-wise scaling factors act as localized bounds on the update magnitude.

\subsection{Binary, ternary and non-linear low-bit representations}

Binary and ternary neural networks push weight precision toward its extreme limits and both families are surveyed together in \cite{park2025survey}. Binarized networks restrict weights to $\{-1,+1\}$ and replace multiply-accumulate operations with bitwise XNOR/popcount \cite{courbariaux2016binarized}, while XNOR-Net introduces scaling factors to reduce binarization error \cite{rastegari2016xnor}. Ternary weight networks add a zero state, $\{-1,0,+1\}$, providing intrinsic sparsity while improving representational capacity over binary models \cite{li2016ternary}. Subsequent work learns ternary scales or sparsity more directly: Xu et al.\ introduce a self-learning quantization factor for ternary networks in a federated setting \cite{xu2022ternary} and Deng and Zhang regularize the proportion of zeros, since a fixed threshold leaves ternary sparsity uncontrolled \cite{deng2022sparsity}. Beyond direct ternarization, richer low-bit representations improve expressiveness under extreme compression. Binary Quadratic Quantization (BQQ) approximates real-valued matrices using quadratic combinations of binary matrices with independent scaling coefficients \cite{kuroki2025binary}. Although BQQ improves reconstruction, its quadratic formulation introduces combinatorial or second-order optimization that can become challenging for large convolutional kernels. Our work follows the idea of complementing a primary low-bit representation with an additional compensation term, but replaces binary quadratic expansion with trainable ternary low-rank factors optimized end-to-end by gradient descent.

\subsection{Matrix factorization and joint low-rank quantization}
Low-rank matrix and tensor factorization compresses networks by exploiting parameter
redundancy, expressing a weight matrix as a product or a sum of lower-rank factors
\cite{de2021survey}. Subsequent work couples the decomposition across layers \cite{sun2020deep}
and treats rank selection and post-decomposition training as a single problem rather than two
\cite{eo2023effective}. The separable
arrangement used at inference here follows Jaderberg et al.~\cite{jaderberg2014speeding}, who split a convolution into
a $d\times1$ and a $1\times d$ pass; their factors stay
real-valued, whereas QDTer constrains both to $\{-1,0,+1\}$. Fixed-point factorized networks
approximate each kernel by a semidiscrete decomposition $W\approx XDY^{\top}$ with ternary $X,Y$
and show that such factorization can be carried out in an unsupervised manner without labelled
fine-tuning \cite{wang2020unsupervised}. QDTer
keeps the ternary constraint but learns the factors by gradient descent and evaluates the layer as
a single pair of ternary passes, without rematerializing a dense kernel. A related line couples
low-rank structure with quantization for fine-tuning rather than deployment: QLoRA learns
\emph{continuous} low-rank adapters over a frozen low-bit base \cite{dettmers2023qlora}, targeting
training-time memory rather than a ternary, reconstruction-free inference path.
QDTer instead stores and executes ternary factors unchanged on memory-bounded edge hardware.
Two adjacent directions remain open for this form of compression: decomposing the repeated
blocks of a detector jointly rather than layer by layer \cite{chen2023joint} and combining the
factorization with structured pruning \cite{zniyed2024efficient}.

\subsection{Knowledge distillation for compact models}
Knowledge distillation (KD) transfers representation capacity from a large teacher to a
compact student \cite{hinton2015distilling}; the resulting families of methods are reviewed in
\cite{gou2021knowledge} and their adaptation to detection in \cite{li2023object}. Beyond matching softened logits, relational variants transfer geometric structure in the feature space \cite{park2019relational}. For detectors, structured distillation attributes the failure of classification-style KD on detection to foreground-background imbalance and missing inter-pixel relation transfer \cite{zhang2023structured} and localization distillation transfers localization knowledge by mimicking localization logits rather than imitating features \cite{zhengetal2023localizationdistillationforobjectdetection}. On nano-UAV platforms, distillation has also been used to shrink navigation networks to extreme memory footprints while retaining closed-loop flight performance \cite{lamberti2024distilling}. Relational
supervision is particularly suited to heavily quantized students, whose discrete decision
boundaries cannot faithfully reproduce the continuous activations of a full-precision
teacher. Building on this observation, QDTer adopts the inter-channel correlation formulation of
Liu et al.~\cite{liu2021exploring}, who match the Gram matrix of channel responses between
a full-precision teacher and student for classification and segmentation. We apply the
same relational target to a different problem: recovering detection accuracy for a heavily
quantized ternary student, where matching the teacher's exact activations is infeasible and
only their correlation structure can be preserved. Pairing distillation with extreme quantization
in this way is itself an established combination \cite{pei2023quantization}.

\subsection{Quantized object detection on edge and UAV platforms}
Recent work tackles full quantization of detectors directly. Reg-PTQ identifies the regression head as the main obstacle and introduces a regression-specialized PTQ scheme that
reports a 5.4$\times$ storage reduction at INT4~\cite{ding2024reg}. AQ-DETR extends low-bit quantization to detection transformers with auxiliary
queries~\cite{wang2024aq}. These methods remain at INT4/INT8 and do not reach a sub-2-bit ternary regime. In single-stage detectors, activation distributions can be highly skewed and regression heads span different dynamic ranges, which causes uniform quantization grids to collapse. Q-YOLO mitigates activation-distribution imbalance with a unilateral histogram-based calibration scheme, yet such techniques remain largely confined to INT8 and do not extend
to sub-2-bit ternary precision \cite{wang2023q}. At the inference-system level, Zhu et al.~\cite{zhu2022tab} optimize ternary and binary inference on CPU/GPU platforms using bit-packed representations and bitwise operations. In contrast, QDTer focuses on separable ternary decomposition and reconstruction-free inference for object detectors. Complementary UAV work reduces cost by redesigning the detector rather than lowering precision: LMWP-YOLO cuts parameters by $52.51\%$ on a small-drone benchmark~\cite{zhou2025improved}, dual-domain attention improves small-object aerial detection on VisDrone-scale settings~\cite{wang2026dualdomain} and fully on-board nano-UAV trackers such as FeatherYOLO demonstrate that lightweight YOLO variants can meet milliwatt-level onboard compute budgets~\cite{su2026aiwing}. Thermal
benchmarks such as HIT-UAV~\cite{suo2023hit} and visible-spectrum datasets such as
VisDrone~\cite{zhu2021detection} illustrate these challenges under tight size, weight and power budgets, but they
do not by themselves supply a reconstruction-free ternary detector for a companion CPU.

\subsection{Research gap and objective}
\label{sec:gap}

Consequently, existing studies face three main limitations. First, Post-Training Quantization (PTQ) techniques for detectors are generally limited to INT4/INT8 precision. Second, Binary Quadratic Quantization (BQQ) relies on mixed-integer optimization with Hessian-based coefficient solving, which can become unstable for large convolutional kernels. Finally, hybrid methods employing low-rank decomposition often reconstruct dense weights during inference. To address these limitations and investigate their practical deployment in resource-constrained aerial systems, we propose Quantized Distilled Ternary Decomposition (QDTer), described in Section~\ref{sec:method}. The main contributions of this work are as follows.

\begin{itemize}
    \item A novel Quantized Distilled Ternary Decomposition (QDTer) framework for compressing convolutional object detectors. QDTer combines rank-one separable ternary decomposition, reconstruction-free inference and relational feature distillation. Its ternary factors are jointly optimized through a straight-through estimator, avoiding the Hessian-based coefficient-solving procedure used in BQQ, while $1\times1$ convolutions and the DFL head remain at higher precision.

    \item A systematic characterization of the accuracy-footprint-throughput trade-off of QDTer across YOLOv8n, YOLOv11n and YOLOv12n on HIT-UAV. QDTer reduces serialized model size by up to $49\%$ and improves single-thread CPU throughput by up to $2.16\times$. Additional experiments examine larger YOLO variants, VisDrone and INT4/INT8 PTQ baselines. We also prove that the QDTer representation is strictly more compact than FP16 for every decomposed layer (\ref{app:proofs}).

    \item A custom-designed sub-250\,g foldable nano-UAV platform for resource-constrained aerial perception, including the co-design of the airframe, folding mechanism, sensing hardware and onboard computing system. The platform integrates a Raspberry~Pi~5 companion computer and an InfiRay P2 Pro thermal camera, providing a flexible testbed for evaluating and deploying compressed detection models under realistic aerial constraints.

    \item An end-to-end workflow connecting task-specific fine-tuning, QDTer compression, embedded inference and real-time in-flight validation on the custom UAV platform. The same HIT-UAV-trained nano models are evaluated through labelled test-set replay and real-time aerial inference, demonstrating practical onboard deployment. QDTer-compressed YOLOv8n achieves 18.6\,FPS under single-thread execution on the Raspberry~Pi~5.

\end{itemize}

\section{Preliminary}
\subsection{Quantization operator \texorpdfstring{$Q(x)$}{Q(x)}}
The uniform quantization operator is the foundation of most quantization methods.  Mathematically, the quantization operator is defined by \begin{equation} r_q=\left\lfloor\frac{r}{S}\right\rceil-Z_0, \end{equation} where $r \in \mathbb{R}$ is the real value to be quantized (e.g., weight or activation of a neural network),
$
S \in \mathbb{R}^{+}
$
is the scale factor that determines the resolution of the quantization domain and $
Z_0 \in \mathbb{Z}
$ is the zero-point, allowing accurate mapping of the real value 0 to the integer domain. The operator $\lfloor\cdot\rceil$ represents rounding to the nearest integer. From a geometric perspective, quantization divides a continuous space into discrete intervals of width $S$, where every value within the same interval is represented by the same integer value. Therefore, quantization can be seen as a discrete approximation of the real space. The process of approximating real values from the integer domain, called dequantization, is performed by
\begin{equation}
r_{deq}=S\bigl(r_q+Z_0\bigr)\approx r.
\end{equation}
The value $r_{deq}$ is only an approximation of $r$ due to the rounding effect during quantization. The quantization error is
\begin{equation}
\varepsilon = r_{deq}-r.
\end{equation}

\subsection{Matrix factorization}
The core idea of matrix factorization (MF) is to represent or approximate a large-scale weight matrix or data matrix $W$ through a combination of lower-rank matrices, thereby reducing the dimensionality of the representation, compressing information and exploiting the hidden structure of the data. From the basic low-rank matrix approximation (LRMA) problem, many extensions have been developed, such as singular value decomposition (SVD), nonnegative matrix factorization (NMF), binary matrix factorization (BMF) and deep matrix factorization (Deep MF).

In general, the decomposition process can be modeled as follows.
\begin{equation}
W \approx f(\mathcal{A}, \mathbf{a}),
\end{equation}
where $\mathcal{A} = \{A_i\}_{i=1}^{c}, \quad
A_i \in \mathbb{R}^{m_i \times n_i},$
is the set of basis matrices (latent factors) and $\mathbf{a} = (a_1,a_2,\ldots,a_c)$ is the set of coefficients or combined parameters. The mapping function
\begin{equation}
f : \prod_{i=1}^{c}\mathbb{R}^{m_i\times n_i} \times \mathbb{R}^c
\rightarrow \mathbb{R}^{m\times n}
\end{equation}
describes the mechanism for restructuring matrix $W$ from latent components.

In many practical cases, $f$ is chosen as a linear combination,
\begin{equation}
W \approx \sum_{i=1}^{c} a_i A_i,
\end{equation}
or as a multi-stage decomposition,
\begin{equation}
W \approx A_1A_2\cdots A_c,
\end{equation}
corresponding to shallow factorization and deep factorization models. Additional constraints on $A_i$, such as non-negativity, binarity, orthogonality or sparsity, play a crucial role in controlling the expressiveness of the model, its explainability and computational efficiency. From this perspective, SVD, NMF, BMF and Deep MF can be viewed as special cases of a unified optimization method, where the goal is to find the optimal latent factor set such that the reproduction error
\begin{equation*}
\mathcal{L}(W,\hat{W}) = d(W,\hat{W})
\end{equation*}
is minimized under predefined structural constraints.

\subsection{Knowledge distillation}
Originally proposed in the seminal work by Hinton et al.~\cite{hinton2015distilling}, Knowledge Distillation (KD) provides a general approach to bridge the capacity gap between a large teacher network $T$ and a compact student network $S$. In its most general form, the student is trained to match a chosen \emph{knowledge representation} of the teacher and the optimization objective combines task supervision with a knowledge-transfer term,
\begin{equation}
    \mathcal{L}_{\text{KD}}
    = \lambda_{1}\,\mathcal{L}_{\text{task}}\bigl(y, S(x)\bigr)
    + \lambda_{2}\,\mathcal{D}\bigl(\Phi_T(x), \Phi_S(x)\bigr),
    \label{eq:kd_general}
\end{equation}
where $y$ is the ground-truth label, $\mathcal{L}_{\text{task}}$ is the original task loss, $\Phi_T(\cdot)$ and $\Phi_S(\cdot)$ extract the transferred knowledge from the teacher and the student, $\mathcal{D}(\cdot,\cdot)$ is a divergence or distance measuring their discrepancy and $\lambda_{1},\lambda_{2}$ balance the two terms. Different choices of $\Phi$ and $\mathcal{D}$ recover the main families of KD. In classical logit-based KD, $\Phi$ returns the output distributions softened by a temperature and $\mathcal{D}$ is the Kullback-Leibler divergence. In feature-based KD, $\Phi$ returns intermediate feature maps matched pointwise. In relation-based KD, $\Phi$ returns structural statistics of the features (e.g., pairwise similarities or channel correlations), so that the student mimics the \emph{geometry} of the teacher's representation rather than its exact activations. In the context of model compression, KD serves as a critical mechanism to recover the performance drop caused by extreme low-precision quantization. The relational feature distillation adopted in this work (Section~\ref{sec:method}) is an instance of Eq.~\eqref{eq:kd_general} with $\Phi$ chosen as channel-correlation matrices and $\mathcal{D}$ as the mean-squared error.

\section{Methodology}
\label{sec:method}
\subsection{Motivation from binary quadratic quantization}

Recent work on Binary Quadratic Quantization (BQQ) \cite{kuroki2025binary} demonstrated that quadratic combinations of binary matrices can improve the expressive capability of low-bit matrix approximation. Given a weight matrix $W$, BQQ represents it as
\begin{equation}
\label{BQQ_decomposition}
W \approx \sum_{i=0}^{p-1} \left( r_i Y_i Z_i + s_i Y_i \mathbf{1} + t_i \mathbf{1} Z_i \right) + u\mathbf{1},
\end{equation}
where $Y_i$ and $Z_i$ are binary matrices and $r_i,s_i,t_i,u$ are continuous coefficients.

Although it is effective, BQQ faces two practical challenges. First, the optimization of the scaling coefficients relies on solving a quadratic system involving Hessian inversion, which may become unstable when the Hessian matrix is singular or ill-conditioned. Second, the representational capacity of binary factors remains limited for large convolution kernels under aggressive compression settings. Although our formulation differs substantially from BQQ, the proposed method is inspired by the idea of augmenting a low-rank decomposition with additional compensation terms to improve approximation capability. Instead of employing binary quadratic expansions and Hessian-based
optimization, we introduce trainable ternary low-rank factors optimized end-to-end through gradient descent.

\subsection{A new approach to quantized distilled ternary decomposition}

\subsubsection{Overall structure}
\begin{figure}[htbp]
    \centering
    \includegraphics[width=\linewidth]{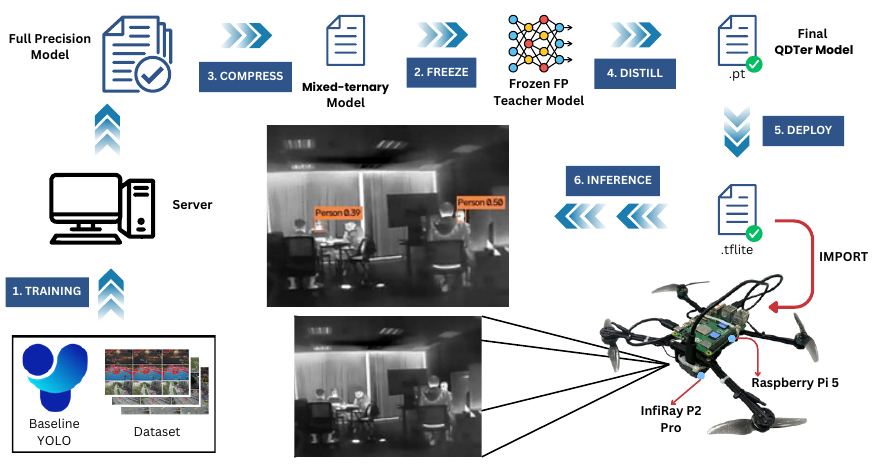}
    \caption{Overview of the proposed QDTer training and deployment pipeline. Offline stages produce a compressed student; the companion computer runs only the exported inference graph.}
    \label{fig:WorkFlow}
\end{figure}

The proposed Quantized Distilled Ternary Decomposition (QDTer) approach proceeds in four stages: offline ternary decomposition, quantized network construction, relational feature distillation and deployment-oriented separable inference. Fig.~\ref{fig:WorkFlow} summarizes this training-to-deployment path. Teacher training, factorization and distillation run offline on a workstation; only the exported TFLite graph is executed on the UAV companion computer (Sec.~\ref{sec:onboard}). The remainder of this section expands stages~1--4 as follows.

\begin{enumerate}
\item \textbf{Offline ternary decomposition.}
Each full-precision convolution kernel is first reshaped into a two-dimensional matrix and approximated using a low-rank ternary decomposition. Continuous latent matrices are optimized and subsequently projected into ternary representations through a straight-through estimator (STE). Simultaneously, a per-output-channel scaling vector is learned to compensate for the representational limitations introduced by ternary quantization.
\item \textbf{Quantized network construction.}
The original \texttt{Conv2d} layers are replaced by lightweight \texttt{QDTerSeparableConv} modules. Instead of storing dense floating-point kernels, each converted layer stores only the ternary factors $Y,Z$ and a per-output-channel scaling vector $h$.
\item \textbf{Relational feature distillation.}
The compressed network is further refined through knowledge distillation. A frozen full-precision teacher network transfers channel-wise relational knowledge to the quantized student network while preserving the original detection objective.
\item \textbf{Deployment-oriented inference.}
During deployment, each convolution is reformulated as two sequential ternary passes exploiting the separable structure of the decomposition. The continuous scaling vector is applied directly to the output feature map, which eliminates the need to reconstruct dense convolution kernels during forward propagation and significantly reduces memory overhead.
\end{enumerate}
\subsubsection{Proposed matrix factorization}
\label{sec:method:factorization}

\begin{figure}[htbp]
    \centering
    \includegraphics[width=1\linewidth]{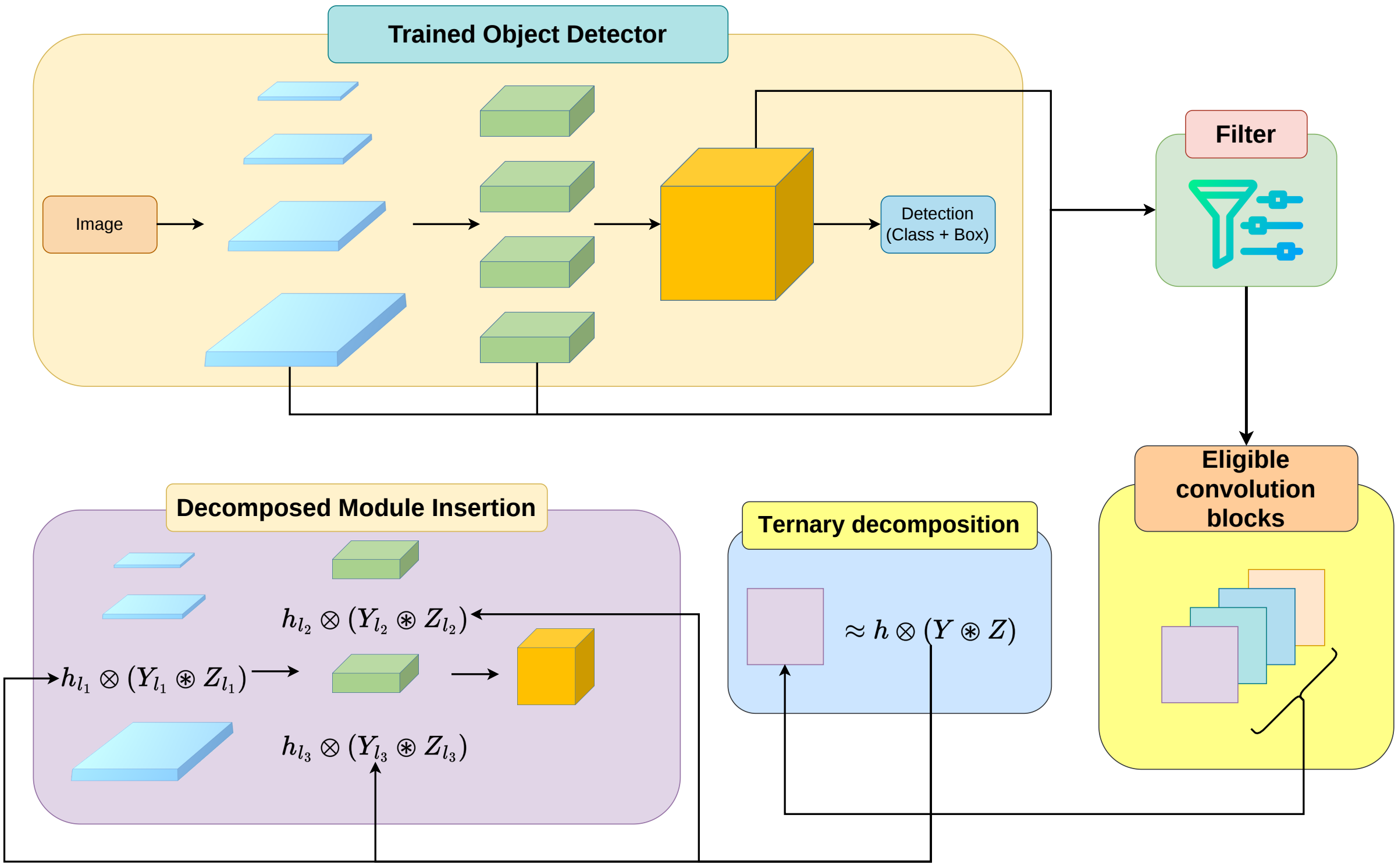}
    \caption{Offline weight decomposition at the detector level. Eligible spatial convolutions
    (excluding $1{\times}1$ and the DFL head) are replaced by
    $\hat{W}=h\otimes(Y\circledast Z)$, with ternary factors stored in INT8 and $h$ in FP16.}
\label{fig:QDTer_Decomposition}
\end{figure}

The decomposition module operates offline on a per-layer basis. Each full-precision
kernel is approximated by low-rank ternary factors together with a per-output-channel
scaling vector. The procedure consists of three stages, namely defining the decomposition
formulation, enabling differentiable ternary optimization through a straight-through
estimator and optimizing the factors using a composite reconstruction objective. Figure~\ref{fig:QDTer_Decomposition} illustrates this decomposition at the detector level
and the resulting stored tensors.

As shown in Fig.~\ref{fig:QDTer_Decomposition}, the pipeline starts from a trained
full-precision detector. A filtering step retains only spatial convolutions with kernel
size larger than $1{\times}1$ and excludes the DFL projection in the detection head,
which we leave at higher precision. Each eligible kernel is then approximated by the
rank-one ternary factorization $\hat{W}=h\otimes(Y\circledast Z)$ and reinserted as a
\texttt{QDTerSeparableConv} module, so the network topology is unchanged while the stored
representation becomes the ternary factors and the channel-wise scales. The per-layer
optimization that produces $\{Y,Z,h\}$ is detailed next.
\paragraph{Stage 1. Structural formulation}
The decomposition is inspired by the structural philosophy of BQQ
(Eq.~\eqref{BQQ_decomposition}) but differs substantially from its formulation. Instead of
the summation form in Eq.~\eqref{BQQ_decomposition}, we retain only a single ternary term.
The cost of the summation form is amplified by the separable inference scheme of
Section~\ref{inference_acceleration}, because each ternary term is itself evaluated as two
sequential convolutions, one along the kernel width and one along the remaining
dimensions. A decomposition with $T$ ternary terms requires either $T$ conventional convolutions or $2T$ depthwise-separable convolutions together with $T$ intermediate feature maps per layer. This is costly for the original form. In general, it
expands to $3p+1$ convolutions or $6p+2$ depthwise-separable convolutions and even at $p=1$, the four terms already require either eight depthwise-separable convolutions or four conventional convolutions together with four stored activations. Fusing the terms into a dense kernel would
remove this overhead but forfeits the benefit of the decomposition, while evaluating them
sequentially keeps memory low only at the price of substantially higher latency and lower
throughput. We therefore reduce the decomposition to a single ternary term, which
collapses inference to a single pair of depthwise-separable convolutions and one intermediate feature
map. Because this sharply lowers representational capacity, we compensate with an output-channel scaling vector. Since the scaling vector depends only on the output dimension, it can be applied after the convolution without reconstructing the kernel
(Section~\ref{inference_acceleration}). For a kernel
$W_{\mathrm{org}}\in\mathbb{R}^{\mathrm{Out}\times\mathrm{In}\times K_h\times K_w}$, the proposed
approximation is
\begin{equation}
    \label{eq:decomp}
    W_{\mathrm{org}} \approx \hat{W} = h \otimes (Y\circledast Z),
\end{equation}
where
\begin{equation}
    Y \in \{-1,0,1\}^{\mathrm{Out}\times\mathrm{In}\times K_h\times k},
    \qquad
    Z \in \{-1,0,1\}^{k\times K_w},
\end{equation}
are low-rank ternary factors of rank $k$ and $h\in\mathbb{R}^{B}$ is a per-output-channel scaling vector over $B$ output-channel blocks. In our implementation $B=\mathrm{Out}$, giving per-output-channel scaling. The operator $\circledast$ contracts the shared rank dimension $k$ of $Y$ and $Z$ (for $k=1$, an outer product between the $(\mathrm{Out},\mathrm{In},K_h)$ tensor and the
length-$K_w$ vector), while $\otimes$ broadcasts each element of $h$ across its output-channel block.

This factorization deliberately assigns the kernel-width dimension $K_w$ to $Z$ and groups
the remaining dimensions $(\mathrm{Out},\mathrm{In},K_h)$ into $Y$. Isolating $K_w$ in $Z$ is what allows
the convolution to separate into two sequential passes at inference
(Section~\ref{inference_acceleration}), so the layout is dictated by the separable
structure rather than chosen arbitrarily. Because $K_w$ is small, the factored matrix is
highly rectangular. The decomposition thus concentrates the kernel's structure in $Y$
while $Z$ captures a shared width profile, at the cost of a limited width-wise
expressiveness that the scaling vector $h$ and the subsequent distillation stage are
designed to recover.

\paragraph{Stage 2. Smooth ternarization via a straight-through estimator}
Instead of adopting the binary quadratic expansion and Hessian-based coefficient
optimization used in BQQ, we optimize the ternary factors and scaling vector directly by
gradient descent. This avoids the expensive computation of the Hessian matrix. Because
ternary values are non-differentiable, a latent continuous variable $X$ is introduced and
mapped to ternary values through a straight-through estimator. Specifically, we compute
$P=\tanh(X)$ and apply thresholding,
\begin{equation}
\label{eq:ste_tern}
    X_{\mathrm{tern}} = \mathrm{sign}(P)\odot\mathbb{I}(|P|>\tau),
\end{equation}
where $\tau$ is the ternarization threshold and $\mathbb{I}(\cdot)$ denotes the indicator
function. During backpropagation, the gradient is approximated as
$\partial X_{\mathrm{tern}}/\partial X \approx \partial P/\partial X$, thereby preserving
gradient flow through the discrete projection. Consequently, the latent variables
associated with $Y$ and $Z$ are optimized jointly with the continuous scaling vector $h$
using standard gradient-based optimizers.

\paragraph{Stage 3. Composite objective and training}
Each layer is optimized using a composite objective combining a mean squared
error term with a scaled relative Frobenius term that regularizes the
optimization,
\begin{equation}
\label{eq:loss_fac}
    \mathcal{L}_{\mathrm{fac}} = \mathcal{L}_{\mathrm{MSE}} + \alpha\,\mathcal{L}_{\mathrm{Rel}},
    \qquad
    \mathcal{L}_{\mathrm{MSE}} =\mathrm{MSE}(\hat{W},W_{\mathrm{org}}),
    \qquad
    \mathcal{L}_{\mathrm{Rel}} = \frac{\lVert\hat{W}-W_{\mathrm{org}}\rVert_F}
                                     {\lVert W_{\mathrm{org}}\rVert_F+\epsilon}.
\end{equation}
The first term minimizes the element-wise reconstruction error, whereas the second
penalizes the relative Frobenius norm difference to preserve the global structure of the
weight tensor. The coefficient $\alpha$ balances the two loss terms and $\epsilon$
prevents numerical instability. Optimization is performed using Adam together with a
ReduceLROnPlateau scheduler (reducing the learning rate on stagnation) and early stopping. Training terminates when no significant
improvement is observed, thereby avoiding overfitting to residual reconstruction noise.

\begin{figure}[htbp]
    \centering
    \includegraphics[width=0.68\linewidth]{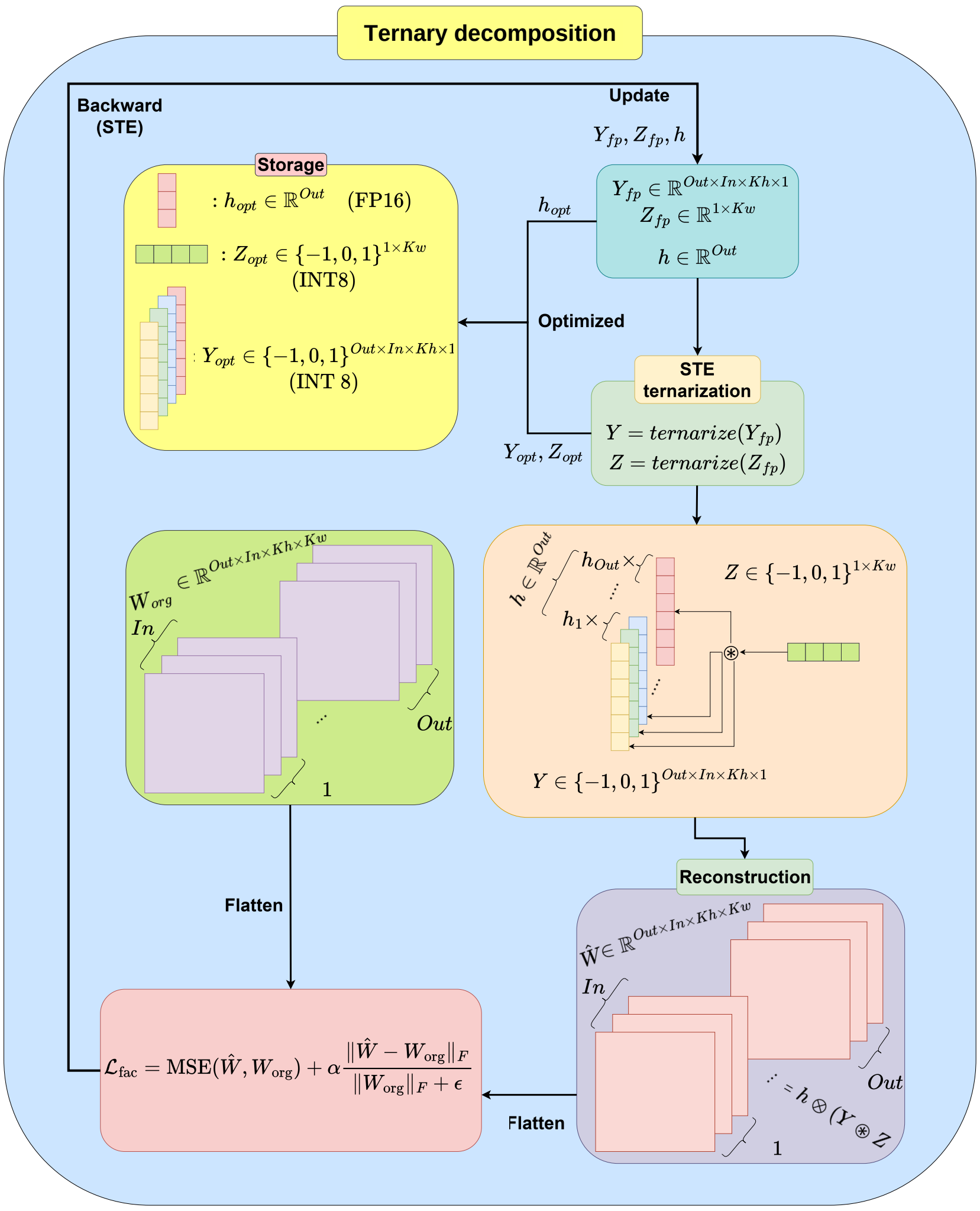}
    \caption{Per-layer offline factorization with STE. Latent factors are ternarized,
    reconstructed as $\hat{W}=h\otimes(Y\circledast Z)$ and fitted to $W_{\mathrm{org}}$
    under $\mathcal{L}_{\mathrm{fac}}$; the optimized $\{Y,Z,h\}$ are stored for deployment.}
    \label{fig:QDTer_Optimization}
\end{figure}

Fig.~\ref{fig:QDTer_Optimization} summarizes this offline loop. Continuous latents
$Y_{\mathrm{fp}}$ and $Z_{\mathrm{fp}}$ are projected to ternary codes by the STE of
Eq.~\eqref{eq:ste_tern}, combined with $h$ to form $\hat{W}$ and compared with
$W_{\mathrm{org}}$ under Eq.~\eqref{eq:loss_fac}. Gradients update the latents through
the STE approximation until early stopping and the resulting ternary factors and scales
are the tensors stored for deployment.

\subsubsection{Relational feature distillation}
Constraining each convolution kernel to a single ternary term inevitably limits its representational capacity, resulting in degraded detection accuracy. Since the ternary factors $Y$ and $Z$ are fixed after the offline decomposition stage, optimizing only the detection loss cannot recover the lost accuracy. We therefore employ a relational feature distillation strategy using the original full-precision model as the teacher. Instead of directly matching the teacher's feature activations, we preserve the relational structure encoded by the correlation matrix computed from the detection-head features. Exact activation matching is fundamentally limited because the ternary low-rank student lacks sufficient representational capacity to faithfully reproduce the full-precision feature representation. Accordingly, we match the pairwise correlations of the detection-head features instead of enforcing pointwise agreement between individual activations. The resulting correlation matrix is used as the supervision signal during distillation. Let $T$ and $S$ denote the frozen teacher and the quantized student, respectively. Multi-scale feature maps are extracted from the detection head. For each detection scale $i\in\{1,\ldots,N\}$, the corresponding teacher and student features are denoted by
$F_T^{(i)},F_S^{(i)}\in\mathbb{R}^{N_B\times C_i\times H_i\times W_i}$,
where $N_B$ is the batch size, $C_i$ is the number of channels and $H_i\times W_i$ is the spatial resolution. Each feature map is reshaped into
$F^{(i)}\in\mathbb{R}^{N_B\times C_i\times(H_iW_i)}$
by flattening the spatial dimensions. Each channel vector is then $\ell_2$-normalized as
$\tilde{F}^{(i)}_{u,c}=F^{(i)}_{u,c}/(\lVert F^{(i)}_{u,c}\rVert_2+\epsilon)$,
where $u$ indexes the sample and $c$ indexes the channel.

For each sample, the pairwise channel correlations are computed as
\begin{equation}
    R^{(i)}_{u}
    =
    \tilde{F}^{(i)}_{u}
    \bigl(\tilde{F}^{(i)}_{u}\bigr)^{\!\top}
    \in\mathbb{R}^{C_i\times C_i},
    \qquad
    \bigl(R^{(i)}_{u}\bigr)_{cc'}
    =
    \left\langle
    \tilde{F}^{(i)}_{u,c},
    \tilde{F}^{(i)}_{u,c'}
    \right\rangle ,
\end{equation}
where each entry represents the cosine similarity between two channel responses because the feature vectors are $\ell_2$-normalized. Consequently, $R^{(i)}$ characterizes the channel-correlation structure at detection scale $i$. The proposed relational distillation minimizes the discrepancy between the teacher's and student's correlation matrices using the mean squared error,
\begin{equation}
\label{eq:loss_distil}
    \mathcal{L}_{\mathrm{distil}}
    =
    \frac{1}{N}
    \sum_{i=1}^{N}
    \mathrm{MSE}
    \left(
    R_S^{(i)},
    R_T^{(i)}
    \right).
\end{equation}

The relational distillation loss is jointly optimized with the standard YOLO detection objective,
\begin{equation}
\label{eq:loss_det}
\mathcal{L}_{\mathrm{det}}
=
\alpha_{\mathrm{box}}\mathcal{L}_{\mathrm{box}}
+
\alpha_{\mathrm{cls}}\mathcal{L}_{\mathrm{cls}}
+
\alpha_{\mathrm{dfl}}\mathcal{L}_{\mathrm{dfl}},
\end{equation}
which consists of the bounding-box regression, classification and distribution focal losses. The overall training objective is
\begin{equation}
    \label{eq:loss_total}
    \mathcal{L}_{\mathrm{total}}
    =
    \lambda_{\mathrm{distil}}
    \mathcal{L}_{\mathrm{distil}}
    +
    \lambda_{\mathrm{det}}
    \mathcal{L}_{\mathrm{det}}.
\end{equation}

\begin{figure}[htbp]
    \centering
    \includegraphics[width=0.75\linewidth]{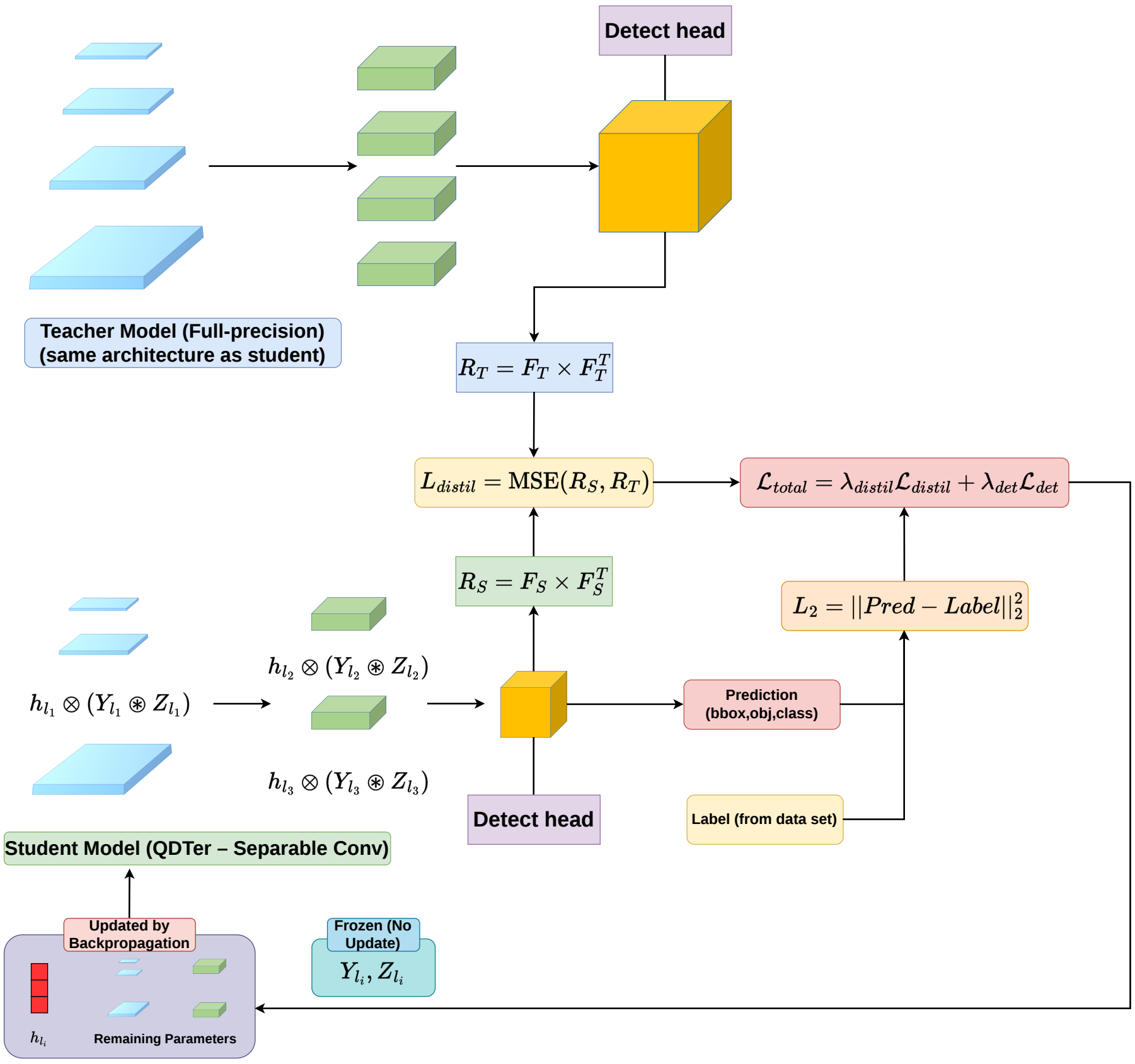}
    \caption{Relation-based distillation pipeline for the proposed QDTer.}
    \label{fig:QDTer_Distillation}
\end{figure}

During training, both the teacher network and the ternary factors $Y$ and $Z$ remain fixed. Only the scaling vector $h$ and the remaining student parameters are optimized using AdamW with a cosine annealing learning-rate schedule. The overall relational distillation method is illustrated in Figure~\ref{fig:QDTer_Distillation}.

\subsubsection{QDTer inference block (separable acceleration)}
\label{inference_acceleration}

A simple implementation would recreate the dense kernel $\hat{W}$ before each
convolution, leading to unnecessary memory allocation and computation and thus negating
the benefit of the decomposition. The proposed inference engine avoids this by
exploiting the separable structure of $\hat{W}=h\otimes(Y\circledast Z)$ at rank $k=1$.
Since $Z\in\{-1,0,1\}^{1\times K_w}$ carries only the kernel-width dimension and
$Y\in\{-1,0,1\}^{O\times I\times K_h\times 1}$ the remaining dimensions, the convolution
factorizes into two sequential ternary passes without ever forming $\hat{W}$. Here $O=\mathrm{Out}$ and $I=\mathrm{In}$ abbreviate the channel counts.

Given an input $X$ and an original convolution with stride $s=(s_h,s_w)$, zero padding
$p=(p_h,p_w)$, dilation $\delta=(\delta_h,\delta_w)$ and $g_{\mathrm{org}}$ groups, the
first pass applies the shared width kernel $Z$ as a depthwise convolution that carries
the width hyper-parameters and is the identity along height,
\begin{equation}
    X_Z = \mathrm{Conv}_{1\times K_w}\!\big(X;\,Z,\;
          s=(1,s_w),\; p=(0,p_w),\; \delta=(1,\delta_w),\; g=I\big),
\end{equation}
a $1\times K_w$ convolution that reuses the same $Z$ for every one of the $I$ input
channels. The second pass carries the height hyper-parameters, acts as the identity
along width and retains the group structure of the original layer,
\begin{equation}
\begin{aligned}
F_{YZ}
&= \mathrm{Conv}_{K_h\times 1}\!\big(
    X_Z;\,Y,\;
    s=(s_h,1),\; p=(p_h,0),\\
&\hspace{3.5cm}
    \delta=(\delta_h,1),\; g=g_{\mathrm{org}}
    \big)
    \in \mathbb{R}^{N_B\times O\times H\times W},
\end{aligned}
\end{equation}
so that each spatial axis is processed exactly once and
$F_{YZ}=\mathrm{Conv}(X;\,Y\circledast Z)$.

Three properties make this path efficient and exact. First, the scale $h$ is applied
\emph{after} convolution rather than folded into a kernel, so $\hat{W}$ is never
materialized at inference and is reconstructed only as an auxiliary interface for export
and evaluation. Second, the factorization holds for arbitrary stride, padding, dilation
and grouping, including depthwise layers, because each pass inherits the corresponding
hyper-parameters of the original convolution. Third, since the factors are ternary,
multiplying them with half-precision activations reduces to sign selection, zeroing and
accumulation, so the computation stays in the activation precision and is numerically
identical to convolving with the reconstructed $\hat{W}$. The width pass, using a single
$1\times K_w$ kernel shared across channels, also reduces the multiply cost of the main
branch by roughly a factor of $K_w$ relative to the dense convolution.

\section{Experiments and results}
\label{sec:experiments}
\subsection{Setup}
This section evaluates QDTer as a compression-to-deployment pipeline for onboard object detection on nano-UAVs. The central systems question is whether a ternary-compressed nano YOLO detector can run on a lightweight companion computer with lower peak RAM and usable CPU throughput, accepting a controlled accuracy cost when necessary. The main experiments therefore use the nano variants YOLOv8n, YOLOv11n and YOLOv12n on HIT-UAV: CPU inference on an AMD Ryzen~9 establishes size, accuracy, throughput and peak RAM (Sec.~\ref{sec:compression}), a leave-one-component-out study isolates design choices (Sec.~\ref{sec:comp_analysis}) and the same weights are then deployed onboard (Sec.~\ref{sec:onboard}). Larger L/X YOLO variants, VisDrone and a weight-only PTQ comparison are reported in~\ref{sec:lx_scale} and~\ref{sec:Visdrone_Workstation} as supporting scale and benchmark studies, not as the deployable operating point.

Offline training and model compression were conducted on a machine equipped with an Intel Xeon Platinum~8462Y CPU, an NVIDIA H100 GPU with 80~GB of memory and 2~TB of system RAM. The H100 is used only for training and offline factorization; it is not used for the reported inference benchmarks. CPU inference experiments in Sec.~\ref{sec:compression} and Sec.~\ref{sec:comp_analysis} were conducted on a local computer with an AMD Ryzen~9 8945HS CPU (8 cores, 16 threads, up to 5.2~GHz). Edge deployment is then evaluated on a custom $226$\,g (sub-250\,g) UAV with a Raspberry~Pi~5 companion computer and an InfiRay P2 Pro thermal camera (Sec.~\ref{sec:onboard}).

Experiments cover three YOLO families, YOLOv8, YOLOv11 and YOLOv12, which differ in backbone design, feature aggregation and detection heads. Unless noted otherwise, all main-text results use the nano scale, which matches the companion-computer budget. The L/X variants appear only in the appendix to show that the same recipe still compresses higher-redundancy detectors.

The decomposition follows Section~\ref{sec:method:factorization}, using
Eq.~\eqref{eq:decomp} at rank $k=1$ with a ternarization threshold $\tau=0.3$ in
Eq.~\eqref{eq:ste_tern}. Rank $k=1$ is the primary operating point reported in the main
experiments because it minimizes stored factors and inference passes; higher ranks that
recover additional accuracy at linearly higher cost are deferred to the rank sweep in
\ref{app:rank}; the choice of $\tau$ is examined in \ref{app:tau}. Each kernel is normalized by its largest absolute entry before
factorization, so that a single $\alpha$ applies to every layer and the constant is
folded back into $h$ afterwards. Each layer is optimized with $\alpha=1$ in
Eq.~\eqref{eq:loss_fac} and a learning rate of $8\times10^{-3}$ for at most 80{,}000
iterations, stopping early after 10{,}000 without improvement and the lowest-loss iterate
is kept. Distillation then runs for 200 epochs at $640{\times}640$ with batch size 8 in
mixed precision, with a learning rate of $10^{-4}$ for both parameter groups, weight decay
$10^{-5}$, annealing to one percent of that rate and gradients clipped to unit norm. The
two terms of Eq.~\eqref{eq:loss_total} are weighted equally,
$\lambda_{\mathrm{distil}}=\lambda_{\mathrm{det}}=1$, the detection term of
Eq.~\eqref{eq:loss_det} retains the default Ultralytics component weights,
and the correlation loss of Eq.~\eqref{eq:loss_distil} is taken over the $N=3$ detection scales of the head. The reported student is the checkpoint at the end of the schedule, so no
model selection touches the evaluation data.

Teachers are trained for 300 epochs at $640{\times}640$ with batch size 16, without
freezing any part of the network. On HIT-UAV they are trained from random initialization,
and accuracy is reported over the three object categories the detectors are
trained on. On VisDrone (appendix only), the models are fine-tuned from COCO-pretrained weights and accuracy is reported over all ten categories. The compression and distillation protocol is otherwise
identical. Model size is the size of the serialized checkpoint, with
optimizer and EMA state stripped from teacher and student alike. CPU throughput and peak RAM were measured at batch size~1 with batch
normalization folded into the preceding convolution for both models; for QDTer this
amounts to folding the affine statistics into $h$ and the convolution bias, which leaves
$Y$ and $Z$ ternary. Each measurement uses 50 warm-up iterations followed by 200 timed inference
passes; throughput varies with device scheduling and is reported as mean and standard
deviation over timed repeats, whereas detection accuracy and peak RAM are deterministic.

\subsection{Compression and efficiency analysis}
\label{sec:compression}
After compression and distillation, the nano QDTer models are converted to TensorFlow Lite (TFLite) for CPU inference. All weights and activations are represented in FP16, except for the ternary factors, which retain their ternary representation. The conversion keeps the compressed model structure without reconstructing the original full-dimension kernels. The QDTer TFLite models are then evaluated on the AMD Ryzen~9 target CPU using a single thread. Inference speed is the main metric, while model size and peak RAM are also recorded. Detection accuracy is evaluated on the HIT-UAV test split using the same trained models.

Table~\ref{tab:accuracy_comparison_main} shows that serialized model size is reduced for all three nano models. The reduction is largest for YOLOv8n at $49\%$ ($5.813\!\to\!2.963$\,MB), followed by YOLOv11n and YOLOv12n at $36.6\%$ and $32.9\%$, respectively. The size reduction does not always lead to lower peak RAM: YOLOv11n and YOLOv12n reduce peak RAM by $13.3$\,MB and $16.2$\,MB, while YOLOv8n shows a small increase of $3.0$\,MB. QDTer also improves throughput for all three models. The speedup is largest for YOLOv8n at $2.16\times$, followed by YOLOv11n and YOLOv12n at $1.59\times$ and $1.35\times$. This result shows that the proposed decomposition can improve single-thread CPU inference speed on the tested platform. Larger L/X detectors and a weight-only PTQ comparison under the same recipe are reported in~\ref{sec:lx_scale}; a VisDrone L/X counterpart is in~\ref{sec:Visdrone_Workstation} and a transfer study on FCOS and RetinaNet is in~\ref{app:other_arch}.

\begin{table}[t]
\centering
\caption{HIT-UAV (nano, single-thread CPU). Model size, detection accuracy, throughput and peak RAM of the full-precision teacher and QDTer (mean$\pm$std over three timed repeats).}
\label{tab:accuracy_comparison_main}

\small
\setlength{\tabcolsep}{3pt}
\renewcommand{\arraystretch}{1.08}

\begin{tabular}{@{}llcccccc@{}}
\toprule
\textbf{Model}
& \textbf{Type}
& \textbf{Size}
& \textbf{mAP@50}
& \textbf{mAP@75}
& \textbf{mAP@50:95}
& \textbf{FPS}
& \textbf{RAM} \\
&
& \textbf{(MB)}
&
&
&
&
&
\textbf{(MB)} \\
\midrule

YOLOv8n
& Teacher
& 5.813
& 0.9244
& 0.6190
& 0.5737
& $11.46\pm0.33$
& $105.0\pm0.2$ \\

YOLOv8n
& QDTer
& \textbf{2.963}
& 0.7624
& 0.3407
& 0.3894
& $\textbf{24.81}\pm0.31$
& $108.0\pm0.1$ \\

\midrule

YOLOv11n
& Teacher
& 5.036
& 0.9280
& 0.6298
& 0.5789
& $15.34\pm1.34$
& $111.0\pm0.2$ \\

YOLOv11n
& QDTer
& \textbf{3.191}
& 0.7568
& 0.3432
& 0.3852
& $\textbf{24.41}\pm0.30$
& $\textbf{97.7}\pm0.1$ \\

\midrule

YOLOv12n
& Teacher
& 5.035
& 0.9320
& 0.6380
& 0.5821
& $11.61\pm2.01$
& $115.8\pm0.1$ \\

YOLOv12n
& QDTer
& \textbf{3.377}
& 0.7908
& 0.3677
& 0.4058
& $\textbf{15.68}\pm0.77$
& $\textbf{99.6}\pm0.0$ \\

\bottomrule
\end{tabular}
\end{table}

Detection accuracy is the cost of this reduction. At mAP@50, the relative accuracy drop ranges from 15.2\% to 18.4\%, with the smallest drop for YOLOv12n and the largest drop for YOLOv11n. The drop is larger at mAP@75, ranging from 42.4\% to 45.5\%. A similar trend is observed for mAP@50:95, where the relative drop ranges from 30.3\% to 33.5\%.

\FloatBarrier

\subsection{Component analysis}
\label{sec:comp_analysis}
This study follows a leave-one-component-out design. Starting from the complete method,
each variant changes exactly one element of the pipeline while every other factor stays
fixed, so that any difference in accuracy is attributable to that element alone. The dataset, teachers, factorization and distillation protocol, hyperparameters and accuracy evaluation match Section~\ref{sec:compression}; the study is run on YOLOv8n. Throughput in this subsection is measured on the same AMD Ryzen~9 host, but absolute FPS must not be compared with Table~\ref{tab:accuracy_comparison_main}: that table reports single-thread TFLite inference, whereas Table~\ref{tab:Component_analysis} uses the multi-thread CPU runtime so that relative speedups among ablated variants remain comparable.

\begin{table}[htbp]
\centering
\caption{Component analysis of QDTer on YOLOv8n. Low-rank, $h$, Distill. and Skip DFL indicate whether the corresponding component is enabled. FPS is multi-thread CPU throughput on the AMD Ryzen~9 (mean$\pm$std), not the single-thread TFLite setting of Table~\ref{tab:accuracy_comparison_main}. \textit{Collapse} denotes mAP $\approx 0$, where the model remains trainable but produces no valid detections.}
\label{tab:Component_analysis}
\scalebox{0.8}{
\setlength{\tabcolsep}{4pt}
\begin{tabular}{lcccc|cccc}
\toprule
Method & Low-rank & $h$ & Distill. & Skip DFL &
mAP@50 & mAP@75 & mAP@50:95 & FPS \\
\midrule
Full precision & -- & -- & -- & -- &
0.9243 & 0.6190 & 0.5737 & $16.69\pm 0.57$ \\
\midrule
w/o Distill.  & \checkmark & \checkmark & \xmark     & \checkmark & \textit{collapse} & \textit{collapse} & \textit{collapse} & $29.14\pm 0.4$ \\
w/o $h$       & \checkmark & \xmark     & \checkmark & \checkmark & \textit{collapse} & \textit{collapse} & \textit{collapse} & $23.84\pm 2.35$ \\
w/o Low-rank  & \xmark     & \checkmark & \checkmark & \checkmark & 0.9158 & 0.5830 & 0.5534 & $17.13\pm 0.02$ \\
Factorize DFL & \checkmark & \checkmark & \checkmark & \xmark     & \textit{collapse} & \textit{collapse} & \textit{collapse} & $28.53\pm 0.33$ \\
\midrule
QDTer (full)  & \checkmark & \checkmark & \checkmark & \checkmark &
0.7623 & 0.3407 & 0.3894 & $29.1\pm 0.03$ \\
\bottomrule
\end{tabular}
}
\end{table}

Table~\ref{tab:Component_analysis} isolates the contribution of each component of QDTer on
YOLOv8n, starting from the complete method and changing one element at a time. Removing
distillation (\textit{w/o Distill.}) evaluates the factorized model directly after
the factorized modules are inserted, which isolates how much accuracy is recovered by retraining rather than
carried by the factorization itself. Removing the per-output-channel scale
(\textit{w/o~$h$}) leaves a purely ternary reconstruction $W\approx Y\circledast Z$.
Replacing the low-rank factorization (\textit{w/o Low-rank}) ternarizes the full kernel,
$W\approx h\otimes\mathrm{tern}(W)$, keeping the same threshold and scale but reducing
inference to a single dense convolution rather than the two separable passes of
Section~\ref{inference_acceleration}. Finally, \textit{Factorize DFL} extends the quantized set to the distribution-projection layer that the complete method keeps in full precision.

Three of the four variants collapse. Distillation, the scale $h$ and keeping the DFL layer in full
precision are therefore not tuning choices: each is essential and removing any one of them causes the method to fail. The collapse without distillation is the
clearest of the three. The factorized network alone carries almost no working detector and the accuracy in Table~\ref{tab:Component_analysis} comes from the retraining stage rather than from the factorization. The collapse without $h$ shows the same for the scale:
a ternary kernel has three possible values, so it cannot match the range of the original weights on its own.

Only \textit{w/o Low-rank} survives and it survives well. It reaches $0.9158$ mAP@50,
which is $99.1\%$ of the full-precision model, but it runs at $17.13$ FPS against $16.69$
for full precision under the same multi-thread protocol. Ternarizing the kernel as a whole is therefore almost free in accuracy
and brings no speed-up at all, because the layer still performs one dense convolution. The
low-rank factorization is what changes the cost of the layer. Full QDTer runs at $29.1$
FPS, $1.70$ times faster than the same model without the factorization and it pays
$0.15$ mAP@50 for that. The factorization is kept for separable inference and for the
smaller weight budget, not because it improves accuracy.

The loss is larger under a stricter threshold. Against \textit{w/o Low-rank}, full QDTer
loses $17\%$ at mAP@50 and $42\%$ at mAP@75. The model still finds the objects, but the
boxes it draws are less tight. The L/X PTQ baselines in
\ref{model_training_experiment} behave in the same way. Box position is the first
thing to suffer and it is where most of the gap to full precision remains.

\FloatBarrier

\subsection{Onboard drone deployment and evaluation}
\label{sec:onboard}
\subsubsection{Drone platform and deployment pipeline}

Following the pipeline in Fig.~\ref{fig:WorkFlow}, the compressed student is serialized for edge execution. Ternary factors are stored in an INT8 container, the scaling vector and remaining tensors in FP16 and the network is converted to TensorFlow Lite, which executes each decomposed layer as two sequential ternary convolutions without materializing a dense kernel (Section~\ref{inference_acceleration}). Batch normalization is folded into $h$ and the convolution bias so that the exported graph matches the measured hardware configuration. Conversion applies post-training full-integer quantization: convolution weights receive one symmetric INT8 scale per output channel, activations a per-tensor scale calibrated on $200$ held-out frames and biases an INT32 accumulator scale. The ternary factors are preserved exactly under this scheme, since $\max|Y|=\max|Z|=1$, the per-channel scale is $1/127$ and $\{-1,0,+1\}$ maps onto $\{-127,0,+127\}$ without rounding, so quantization error is confined to the scales $h$, the non-factorized $1{\times}1$ layers and the head. The dense teacher is converted by the identical procedure and calibration set, so the comparison isolates the factorization rather than the deployment pipeline.

The TFLite model runs on a Raspberry Pi~5 companion computer (Broadcom BCM2712 quad-core Arm Cortex-A76 at 2.4~GHz, 8~GB LPDDR4X SDRAM) mounted on our custom-built quadrotor. Take-off mass is $226$\,g, including the companion computer and the thermal camera, which keeps the airframe in the sub-250\,g class. Perception uses an InfiRay P2 Pro thermal camera connected over USB Type-C as a UVC device. The camera provides a $256{\times}192$ long-wave infrared stream at $25$\,Hz from a $12\,\mu$m detector (spectral band $8$--$14\,\mu$m, NETD $\leq 40$\,mK, mass $9$\,g, field of view $56.0^{\circ}{\times}42.2^{\circ}$). This payload stays in the same thermal-infrared regime as HIT-UAV, so the compressed HIT-UAV weights are deployed without a visible-spectrum camera and without further training or recalibration onboard. With QDTer optimization kept offline on the H100 workstation and inference run online on the UAV, the airframe is free of training-time memory and power costs.

\begin{figure}[htbp]
    \centering
    \begin{subfigure}[t]{0.29\linewidth}
        \centering
        \includegraphics[width=\linewidth]{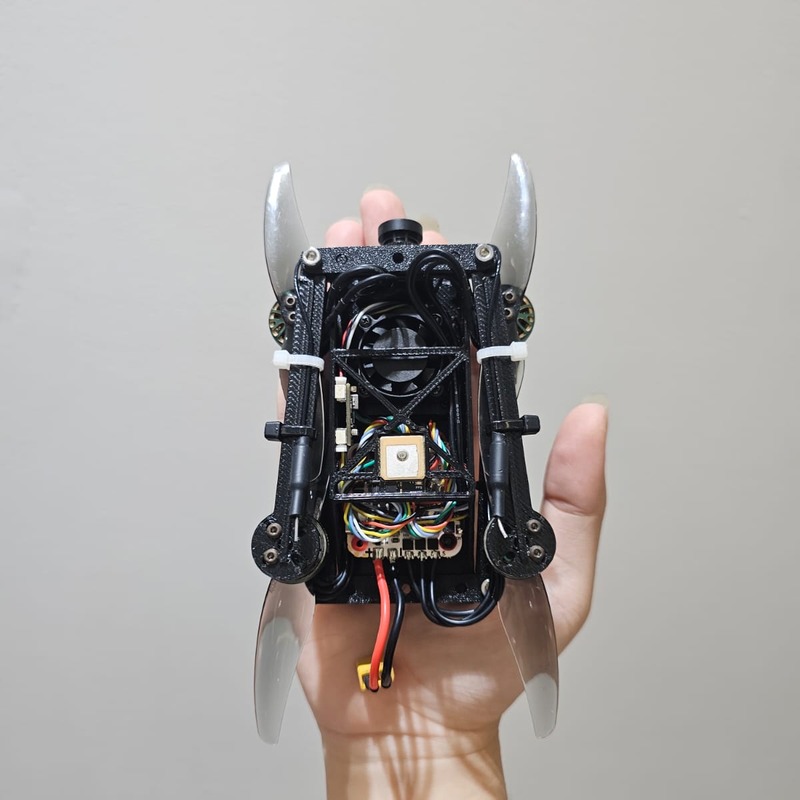}
        \caption{Folded (pocket-ready)}
        \label{fig:drone_folded}
    \end{subfigure}\hfill
    \begin{subfigure}[t]{0.29\linewidth}
        \centering
        \includegraphics[width=\linewidth]{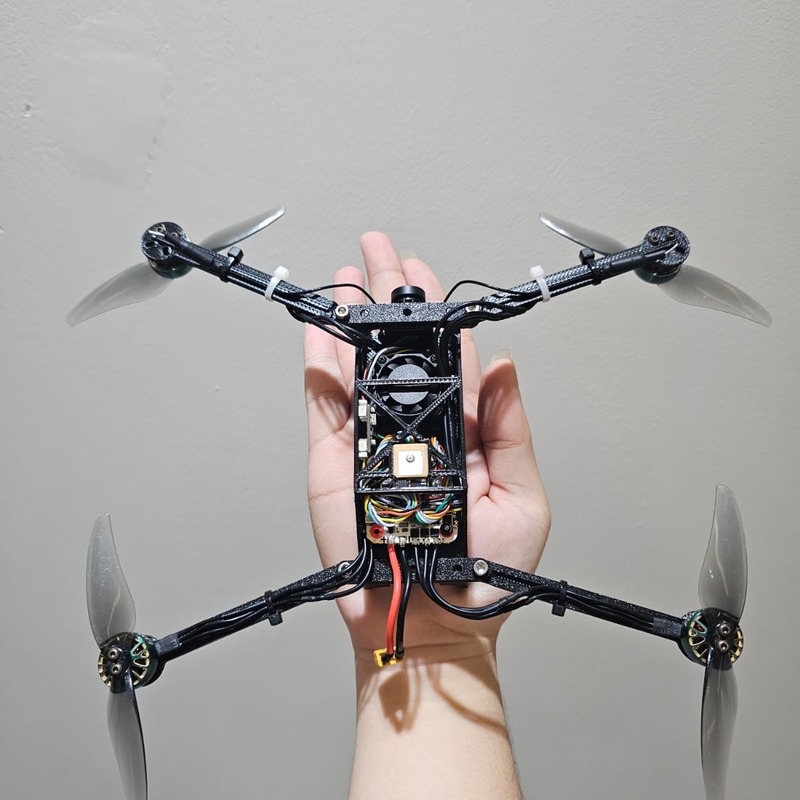}
        \caption{Arms deployed}
        \label{fig:drone_unfolded}
    \end{subfigure}\hfill
    \begin{subfigure}[t]{0.39\linewidth}
        \centering
        \includegraphics[width=\linewidth]{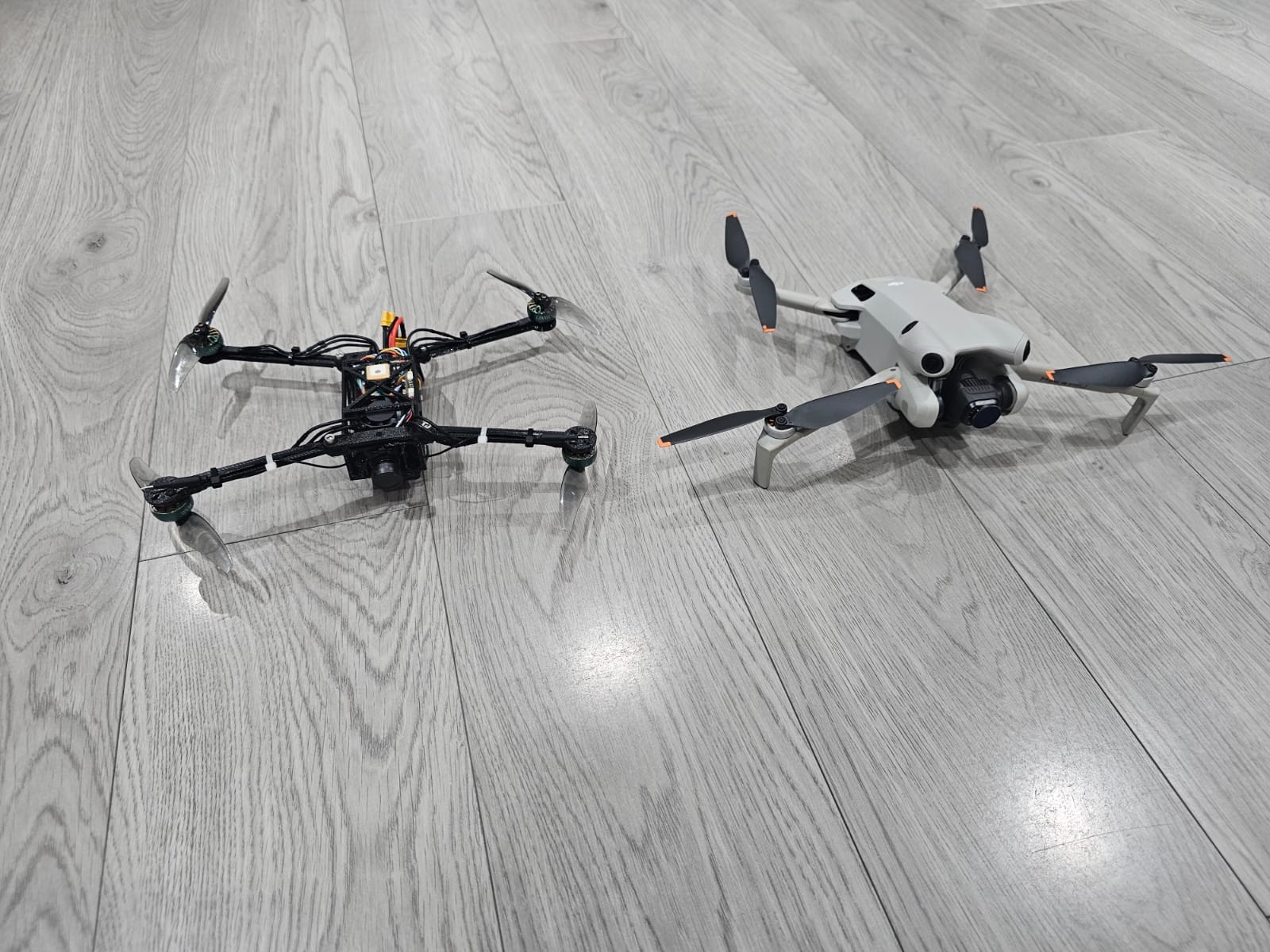}
        \caption{Vs.\ DJI Mini~4}
        \label{fig:drone_vs_mini4}
    \end{subfigure}
    \caption{Our custom-built nano-UAV platform used for QDTer deployment with a take-off mass of $226$\,g. (a)~Folded pocket-ready envelope; (b)~flight pose with arms deployed; (c)~scale check against a DJI Mini~4 (right).}
    \label{fig:drone_platform}
\end{figure}

Fig.~\ref{fig:drone_platform} documents the airframe that carries this payload. Folding the arms (a) reduces the envelope to palm size, so the vehicle is pocket-ready for indoor carry; deploying the arms (b) is the flight configuration, still scaled against the same adult hand. A side-by-side view with a DJI Mini~4 (c) places that envelope next to a widely recognized sub-250\,g consumer baseline.

\subsubsection{Two inference protocols}
The same exported TFLite models are evaluated in two distinct inference settings. They share weights, but they do not share metrics.

\textbf{(i) Test-set inference.} Detection accuracy is measured on the labelled HIT-UAV test split, replayed on the Raspberry~Pi~5. Frames are resized to the training resolution, detections are scored against ground-truth boxes and $\mathrm{mAP}@50$ / $\mathrm{mAP}@75$ are reported together with the companion-computer throughput obtained while looping that split. This protocol answers whether the INT8-exported student still detects the three HIT-UAV categories after factorization, distillation and TFLite conversion. It does not use the live drone stream.

\textbf{(ii) In-flight real-time inference.} The identical TFLite graph is executed onboard during indoor flight. Live thermal frames from the InfiRay P2 Pro are captured on the Raspberry~Pi~5, resized and passed through the detector in a closed perception loop with no ground-station offload. This protocol records inference FPS and peak resident-set size (RAM) under flight sensing, vibration and thermal load. Because the in-flight stream has no HIT-UAV-style box annotations, we do not report mAP on the live footage. Qualitative overlays confirm that detections are produced in the loop; the quantitative accuracy claim remains Protocol~(i).

\subsubsection{Results}
\paragraph{Test-set inference on the companion computer}
Onboard experiments use the nano variants YOLOv8n, YOLOv11n and YOLOv12n. Table~\ref{tab:accuracy_speed_thread_ablation} reports mAP on the HIT-UAV test split together with peak RAM and FPS on the Raspberry~Pi~5 while replaying that split. mAP and peak RAM are deterministic for fixed weights; FPS is mean $\pm$ std over three repeats.

\begin{table}[htbp]
\centering
\caption{HIT-UAV test-split inference on the Raspberry~Pi~5 (INT8 teacher vs.\ QDTer).}
\label{tab:accuracy_speed_thread_ablation}
\resizebox{\textwidth}{!}{%
\begin{tabular}{c|ccc|cccc}
\toprule
\textbf{Model} &
\textbf{$\mathrm{mAP}@50$} &
\textbf{$\mathrm{mAP}@75$} &
\textbf{Peak RAM (MB)} &
\textbf{FPS ($T=1$)} &
\textbf{FPS ($T=2$)} &
\textbf{FPS ($T=3$)} &
\textbf{FPS ($T=4$)} \\
\midrule

YOLOv8n (Teacher - W8\textbackslash A8) &
0.920 &
0.596 &
88.6 &
$13.28\pm0.013$ &
$24.07\pm0.064$ &
$32.13\pm0.054$ &
$37.99\pm0.242$ \\

\textbf{YOLOv8n (QDTer - }\hyperlink{precision-notation}{$(W_{\mathrm{ter}}+\mathrm{W8})\backslash\mathrm{A8}$}) &
0.732 &
0.319 &
$\mathbf{79.6}$ &
$\mathbf{18.61}\pm0.028$ &
$\mathbf{32.63}\pm0.077$ &
$\mathbf{42.16}\pm0.226$ &
$\mathbf{48.15}\pm0.145$ \\

\midrule

YOLOv11n (Teacher - W8\textbackslash A8) &
0.901 &
0.567 &
87.6 &
$12.70\pm0.015$ &
$20.38\pm0.037$ &
$24.65\pm0.035$ &
$27.36\pm0.009$ \\

\textbf{YOLOv11n (QDTer - }\hyperlink{precision-notation}{$(W_{\mathrm{ter}}+\mathrm{W8})\backslash\mathrm{A8}$}) &
0.698 &
0.275 &
$\mathbf{80.3}$ &
$\mathbf{15.02}\pm0.016$ &
$\mathbf{23.06}\pm0.061$ &
$\mathbf{27.42}\pm0.213$ &
$\mathbf{29.83}\pm0.237$ \\

\midrule

YOLOv12n (Teacher - W8\textbackslash A8) &
0.924 &
0.606 &
94.2 &
$3.09\pm0.001$ &
$3.72\pm0.002$ &
$3.96\pm0.007$ &
$4.04\pm0.006$ \\

\textbf{YOLOv12n (QDTer - }\hyperlink{precision-notation}{$(W_{\mathrm{ter}}+\mathrm{W8})\backslash\mathrm{A8}$}) &
0.742 &
0.324 &
$\mathbf{82.0}$ &
$\mathbf{3.88}\pm0.003$ &
$\mathbf{4.34}\pm0.006$ &
$\mathbf{4.37}\pm0.089$ &
$\mathbf{4.55}\pm0.007$ \\

\bottomrule
\end{tabular}
}
\end{table}

On this companion board, QDTer deliberately trades some test-set accuracy for a smaller runtime footprint and higher CPU throughput. The INT8 students remain usable on the HIT-UAV test split, with the expected accuracy cost on nano models that have limited redundancy. Peak RAM decreases from 88.6 to 79.6~MB for YOLOv8n, from 87.6 to 80.3~MB for YOLOv11n and from 94.2 to 82.0~MB for YOLOv12n, freeing memory for other onboard processes.

Inference throughput is architecture dependent. QDTer yields the largest gain on YOLOv8n, raising throughput from 38.0 to 48.2~FPS with four CPU threads while cutting memory. Critically, the same model already reaches 18.6~FPS on a single Cortex-A76 core. This single-thread result matters for the weakest compute budgets. Even a board limited to one usable core can still host a deployable YOLO detector at a practical rate. In practice, processing at 30~FPS is considered a real-time video target. However, practical embedded UAV deployments commonly operate between about 14 and 30~FPS under tight onboard budgets. Unlike most reported embedded detectors evaluated on GPU-accelerated Jetson platforms, the proposed system runs entirely on a Raspberry Pi~5 CPU without dedicated AI accelerators, yet stays within that practical throughput range.

When additional cores are available, the unused threads become optional headroom for further autonomy modules, for example person tracking or other post-detection routines, rather than a requirement that detection always share the CPU with flight software. Four-core scaling reaches 48.2~FPS if the mission allocates more compute to perception. In this setting, the relevant question is not whether QDTer matches the teacher exactly, but whether the accuracy loss buys enough RAM and CPU efficiency to keep YOLO deployable from a one-core minimum up to richer multi-module autonomy.

\begin{figure}[htbp]
    \centering
    \begin{subfigure}[b]{0.49\linewidth}
        \centering
        \includegraphics[width=\linewidth]{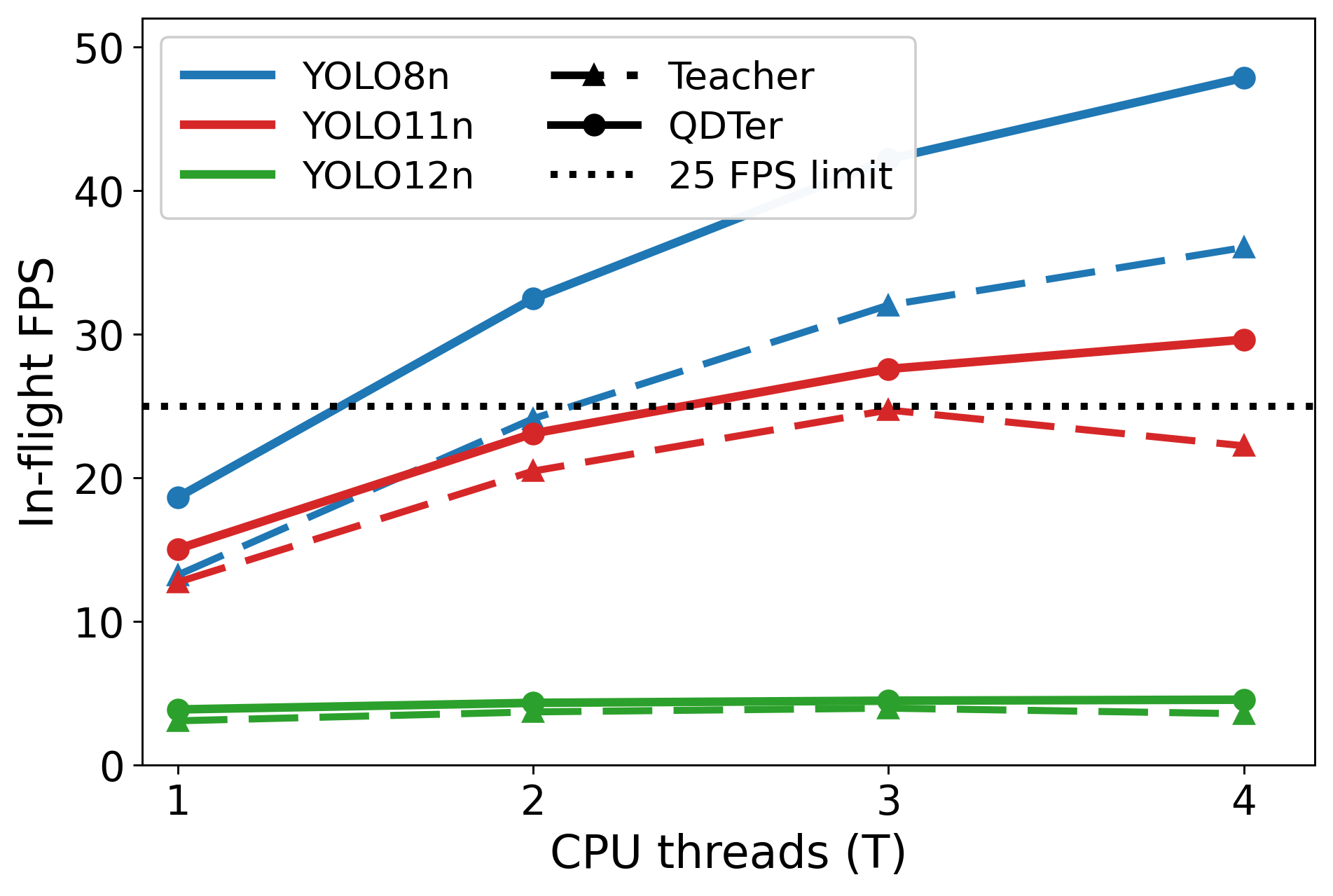}
        \caption{Throughput}
        \label{fig:inflight_throughput_subfig}
    \end{subfigure}
    \hfill
    \begin{subfigure}[b]{0.49\linewidth}
        \centering
        \includegraphics[width=\linewidth]{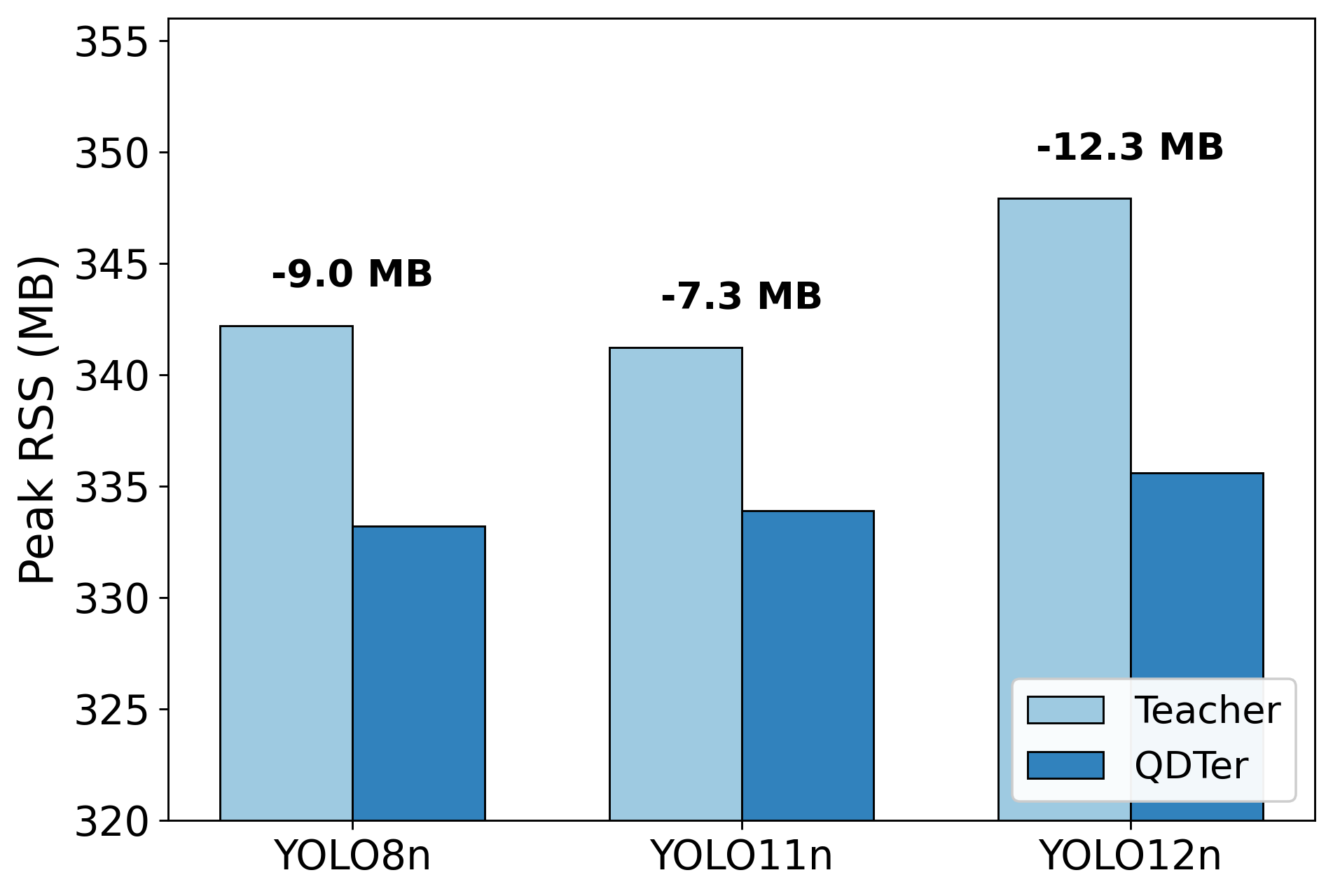}
        \caption{Peak RAM}
        \label{fig:inflight_memory_subfig}
    \end{subfigure}
    \caption{In-flight deployment summary on Raspberry~Pi~5. (a) Throughput from one to four CPU threads for YOLOv8n, YOLOv11n and YOLOv12n, with the $25$ FPS camera limit shown as reference. (b) Peak resident-set size (RAM), showing the memory reduction of QDTer in live flight; the vertical axis starts at $320$\,MB.}
    \label{fig:inflight_fps_Ram_graph}
\end{figure}

Figure~\ref{fig:inflight_fps_Ram_graph} summarizes in-flight performance during indoor flight on the live P2 Pro stream. FPS is the reciprocal of end-to-end frame time (capture, resize, TFLite forward pass and post-processing), reported as mean $\pm$ std over three flights; peak RAM is the maximum resident-set size of the detector process. Because the camera is limited to $25$\,Hz, the horizontal $25$\,FPS line marks the sensing-rate boundary: values above it indicate compute headroom rather than additional sensed frames. No mAP is reported on this unlabelled stream.

The in-flight measurements are consistent with the replayed test-split profile and confirm that the QDTer benefit transfers to live onboard sensing. As seen in the left panel of Fig.~\ref{fig:inflight_fps_Ram_graph}, the solid QDTer curves stay above the dashed teacher curves at every thread count for all three backbones; the right panel shows the paired RAM reduction for the same models. Numerically, QDTer reduces peak RAM by about $7$--$12$\,MB and yields the largest throughput gain on YOLOv8n, from $13.24$ to $18.65$\,FPS at one thread and from $36.03$ to $47.85$\,FPS at four threads, with lower variability in the high-throughput regime. YOLOv11n follows the same trend and, importantly, keeps the four-thread configuration above the $25$\,FPS sensing-rate boundary ($29.62$\,FPS vs.\ $22.23$\,FPS for the teacher), leaving margin for control and perception-side post-processing without frame starvation.

YOLOv12n remains the slowest family in this deployment and neither teacher nor QDTer reaches the camera rate; however, the relative uplift from QDTer is still systematic together with a smaller memory footprint. Overall, the in-flight graph supports the same conclusion as Protocol~(i): in this resource-constrained CPU-only UAV stack, QDTer does not eliminate the accuracy-efficiency trade-off, but it shifts the operating point toward a more deployable regime by converting part of the accuracy budget into stable runtime headroom under real flight conditions.

\FloatBarrier

\section{Conclusion}
\label{sec:conclusion}
We have proposed QDTer as a compression-to-deployment pipeline for onboard object detection on nano-UAVs that rely on lightweight companion single-board computers. Each eligible convolution is factorized into a rank-one separable pair of ternary factors with per-output-channel scaling, optimized offline by a straight-through estimator. Relational feature distillation then recovers part of the accuracy lost to ternarization and a reconstruction-free inference path evaluates the layer as two sequential ternary convolutions without materializing a dense kernel. We further established a per-layer storage reduction relative to an FP16 baseline under the architectural bounds of the evaluated detectors.

Experiments across the nano variants of YOLOv8, YOLOv11 and YOLOv12 support this systems-oriented design. On HIT-UAV, QDTer reduces serialized model size by up to $49\%$ on YOLOv8n and raises single-thread CPU throughput by up to $2.16\times$ (Table~\ref{tab:accuracy_comparison_main}), under a deliberate accuracy-footprint trade-off. Component analysis on YOLOv8n shows that channel-wise scaling, relational distillation and leaving the DFL head unfactorized are all necessary and that the low-rank factorization is chosen for separable inference and storage rather than for maximum accuracy. On a custom $226$\,g UAV with a Raspberry~Pi~5 companion computer, the same recipe lowers peak RAM and raises CPU throughput for nano detectors. YOLOv8n already reaches 18.6\,FPS on a single core, which shows that YOLO remains deployable under a minimal one-core compute budget, while spare cores can optionally host additional autonomy modules such as tracking when more resources are available. That single-core headroom also suggests that the same stack could target weaker companion boards or lighter airframes; validating those platforms is left for future work. Supporting L/X scale results, VisDrone and a weight-only INT4/INT8 PTQ comparison appear in~\ref{sec:lx_scale} and~\ref{sec:Visdrone_Workstation}.

Compiler-assisted fusion and hardware-aware ternary operators on CPU should reclaim further latency and free additional onboard headroom. With that path, QDTer offers a practical route toward nano-UAVs that keep object detection fully onboard under tight memory and mass budgets, instead of trading ``fly light'' for cloud-dependent perception.

\bibliographystyle{unsrt}
\bibliography{references}
\appendix
\renewcommand{\appendixname}{Appendix}
\counterwithin*{table}{section}
\counterwithin*{figure}{section}
\renewcommand{\theHtable}{\Alph{section}.\arabic{table}}
\renewcommand{\theHfigure}{\Alph{section}.\arabic{figure}}

\section{Precision notation}
\label{app:precision}
\hypertarget{precision-notation}{}%
A configuration is written as $(\text{weights})\backslash(\text{activations})$.
The term $W_{\mathrm{ter}}$ denotes the ternary factors $Y$ and $Z$ of Eq.~\eqref{eq:decomp},
whose entries are restricted to $\{-1,0,+1\}$ and therefore carry $\log_2 3 \approx 1.58$ bits each.
Since no common runtime provides a native sub-byte integer type, these entries are held in an
INT8 container under a mapping that preserves the three codes exactly.
The parameters that QDTer leaves unchanged form a second group, which contains the $1\times1$
convolutions, the DFL projection, the per-output-channel scales $h$, the convolution biases and
the batch-normalization parameters. A sum inside the parentheses lists the two groups and the
format of the second one. Three settings appear in this work:
\begin{itemize}
  \item $(W_{\mathrm{ter}}+\mathrm{W}_{\mathrm{FP16}})\backslash\mathrm{FP16}$, in which the unchanged group is
  kept in FP16 and activations are retained in FP16;
  \item $(W_{\mathrm{ter}}+\mathrm{W8})\backslash\mathrm{FP16}$, in which the unchanged group is
  quantized to INT8 and activations are retained in FP16;
  \item $(W_{\mathrm{ter}}+\mathrm{W8})\backslash\mathrm{A8}$, the full-integer TFLite export used
  onboard, in which the unchanged group is quantized to INT8 and activations are quantized to
  INT8 as well.
\end{itemize}
The first two settings share the same ternary factors and differ only in the format of the
unchanged group. The baselines follow the same convention without the ternary term, so
$\mathrm{W4}\backslash\mathrm{FP16}$ and $\mathrm{W8}\backslash\mathrm{FP16}$ denote 4-bit and 8-bit weights
with FP16 activations and $\mathrm{W8}\backslash\mathrm{A8}$ denotes the INT8 teacher exported for the
companion computer.

\section{Mathematical analysis of memory reduction}
\label{app:proofs}

\subsection{Storage cost of the proposed decomposition}
\label{app:proofs:definitions}
Consider a \texttt{Conv2d} layer with weight tensor of shape
$(\text{Out},\text{In},K_h,K_w)$, where $\text{Out}$ is the number of output channels,
$\text{In}$ the number of input channels per group and $K_h,K_w$ the spatial kernel
dimensions. For notational convenience we write
\begin{equation}
    a=\text{Out},\quad b=\text{In},\quad c=K_h,\quad d=K_w .
\end{equation}
Following the structural formulation in Section~\ref{sec:method}
(Eq.~\eqref{eq:decomp}), the factorization operates on the reshaped matrix
$W_{\mathrm{org}}\in\mathbb{R}^{m\times n}$ with
\begin{equation}
    m = \text{Out}\cdot\text{In}\cdot K_h = abc,
    \qquad
    n = K_w = d,
\end{equation}
so that $mn = abcd$ equals the total number of kernel parameters. The decomposition uses
a fixed ternary rank $k=1$, giving the ternary factors
\begin{equation}
    Y\in\{-1,0,1\}^{m\times 1}=\{-1,0,1\}^{abc\times 1},
    \qquad
    Z\in\{-1,0,1\}^{1\times n}=\{-1,0,1\}^{1\times d},
\end{equation}
together with a single per-output-channel scaling vector $h\in\mathbb{R}^{a}$, where each
scaling value is broadcast across the $bc$ rows of its output channel. In the
implementation the factors are stored in their native form
$Y\in\mathbb{R}^{\text{Out}\times\text{In}\times K_h\times 1}$ and
$Z\in\mathbb{R}^{1\times K_w}$, but the entry counts $|Y|=abc$ and $|Z|=d$ are identical
to the reshaped view, so the storage accounting below is unaffected by the reshape.

Table~\ref{tab:yolo_model_stats} summarizes the architectural characteristics of the evaluated detectors. For each model, the entries in the \textbf{Out}, \textbf{In}, $\mathbf{K_h}$ and $\mathbf{K_w}$ columns denote the minimum and maximum values observed across all decomposed convolutional layers, excluding $1\times1$ convolutions and those in the DFL block. These extrema are used to derive the architectural bounds employed throughout the following analysis.
\begin{table}[htbp]
\centering
\caption{Architectural characteristics of the evaluated YOLO models.}
\label{tab:yolo_model_stats}
\begin{tabular}{lccccc}
\toprule
\textbf{Model} & \textbf{Layers} & $\mathbf{Out}~(a)$ & $\mathbf{In}~(b)$ & $\mathbf{K_h}~(c)$ & $\mathbf{K_w}~(d)$ \\
\midrule
YOLOv8L  & 79 & [64, 512] & [3, 512] & [3, 3] & [3, 3] \\
YOLOv8X  & 79 & [80, 640] & [3, 640] & [3, 3] & [3, 3] \\
YOLOv11L & 85 & [32, 512] & [1, 512] & [3, 3] & [3, 3] \\
YOLOv11X & 85 & [48, 768] & [1, 768] & [3, 3] & [3, 3] \\
YOLOv12L & 83 & [32, 512] & [1, 512] & [3, 7] & [3, 7] \\
YOLOv12X & 83 & [48, 768] & [1, 768] & [3, 7] & [3, 7] \\
\bottomrule
\end{tabular}
\end{table}

Across all decomposed layers of these models the following bounds hold:
\begin{equation}
    a \ge 32,\qquad b \ge 1,\qquad c \ge 3,\qquad d \ge 3 .
    \label{eq:bounds}
\end{equation}

\paragraph{Baseline cost}
The original dense kernel contains $abcd$ parameters. Stored in FP16 (16 bits each), its
memory footprint is
\begin{equation}
    \mathrm{Size}(W_{\mathrm{org}}) = 16\,abcd \quad \text{(bits)} .
    \label{eq:size_orig}
\end{equation}

\paragraph{Compressed cost}
The proposed layer stores only $\{Y,Z,h\}$. Because no native sub-byte integer type is
available in standard deep-learning runtimes, the ternary factors are conservatively
stored in an INT8 container (8 bits per entry), while the scaling vector is kept in FP16
(16 bits per entry). Counting the entries,
\begin{equation}
    \underbrace{m}_{|Y|=abc} + \underbrace{n}_{|Z|=d}\ \text{ternary values}
    \quad\text{and}\quad
    \underbrace{a}_{|h|}\ \text{scaling values},
\end{equation}
gives
\begin{equation}
    \mathrm{Size}(\hat{W}) = (abc + d)\cdot 8 + a\cdot 16
    = 8abc + 8d + 16a \quad \text{(bits)} .
    \label{eq:size_approx}
\end{equation}

\subsection{Storage reduction guarantee}
\label{app:proofs:method2}

\begin{proposition}[Per-layer storage reduction]
\label{prop:storage}
For every decomposed convolutional layer satisfying the architectural bounds in
Eq.~\eqref{eq:bounds}, the proposed decomposition is strictly more compact than the FP16
baseline, i.e.\ $\mathrm{Size}(\hat{W}) < \mathrm{Size}(W_{\mathrm{org}})$.
\end{proposition}

\begin{proof}
Using Eq.~\eqref{eq:size_orig} and Eq.~\eqref{eq:size_approx}, the claim is equivalent to
\begin{align}
    8abc + 8d + 16a &< 16abcd \nonumber\\
    \Longleftrightarrow\quad abc + d + 2a &< 2abcd .
    \label{eq:step1}
\end{align}
Collecting the $abc$ terms, this is in turn equivalent to
\begin{equation}
    d + 2a < abc\,(2d-1).
    \label{eq:step2}
\end{equation}
We establish Eq.~\eqref{eq:step2} in three steps.

\smallskip
\noindent\textbf{Step 1 (relate $c$ and $a$).}
By Eq.~\eqref{eq:bounds}, $c\ge 3$ and $a\ge 32$, so
$ac - 2a = a(c-2) \ge 32 > 2$, which gives
\begin{equation}
    2a + 2 < ac .
    \label{eq:bound1}
\end{equation}

\smallskip
\noindent\textbf{Step 2 (introduce $b$).}
Since $b\ge 1$ implies $ac\le abc$, combining with Eq.~\eqref{eq:bound1} gives
$2a + 2 < abc$, hence $d + 2a < abc + d$.

\smallskip
\noindent\textbf{Step 3 (introduce $d$).}
From $d\ge 3$ we have $2d-1\ge 5$, so $abc\,(2d-1) \ge 5\,abc > abc + d$ whenever
$abc > d/4$, which holds for every layer under Eq.~\eqref{eq:bounds} since
$abc \ge 32\cdot1\cdot3 = 96 \gg d$. Combining with Step~2,
\begin{equation*}
    d + 2a < abc + d \le abc\,(2d-1),
\end{equation*}
which is Eq.~\eqref{eq:step2}. As all transformations are equivalences, the proposition
holds for every decomposed layer of the YOLOv8, YOLOv11 and YOLOv12 detectors under the
bounds in Eq.~\eqref{eq:bounds}.
\end{proof}

The bound $a\ge 32$ in Eq.~\eqref{eq:bounds} is taken from the L/X detectors of
Table~\ref{tab:yolo_model_stats}, but the argument does not depend on it: Step~1 only needs
$a(c-2)>2$, which holds for any $a\ge 3$ when $c\ge 3$, and Step~3 only needs $4abc>d$. The
guarantee therefore also covers the narrower layers of the nano detectors.

\subsection{Compression ratio}
\label{app:proofs:ratio}
The achieved compression ratio is
\begin{equation}
    \rho = \frac{\mathrm{Size}(W_{\mathrm{org}})}{\mathrm{Size}(\hat{W})}
         = \frac{16abcd}{8abc + 8d + 16a}
         = \frac{2abcd}{abc + d + 2a}.
    \label{eq:ratio}
\end{equation}
For deep layers, where $abc \gg d$ and $abc \gg a$, the denominator is dominated by
$abc$, so the ratio approaches twice the kernel width,
\begin{equation}
    \rho \;\longrightarrow\; 2d .
\end{equation}
Consequently QDTer attains up to $\rho\approx 6\times$ compression for the dominant
$3\times3$ kernels and up to $\rho\approx 14\times$ for the $3\times7$ kernels of
YOLOv12. Representative per-layer values are listed in Table~\ref{tab:rho}.

\begin{table}[htbp]
\centering
\caption{Representative values of the compression ratio $\rho$ under typical parameter configurations (FP16 baseline, INT8-stored ternary factors, rank $k=1$).}
\label{tab:rho}
\begin{tabular}{lccccc}
\toprule
\textbf{Configuration} & $a$ & $b$ & $c$ & $d$ & $\rho$ \\
\midrule
Typical $3\times3$ layer & 512 & 512 & 3 & 3 & $5.992$ \\
Largest evaluated $3\times3$ layer & 768 & 768 & 3 & 3 & $5.995$ \\
Typical $3\times7$ layer & 512 & 512 & 3 & 7 & $13.98$ \\
Largest evaluated $3\times7$ layer & 768 & 768 & 3 & 7 & $13.99$ \\
Minimum admissible case & 32 & 1 & 3 & 3 & $3.53$ \\
\bottomrule
\end{tabular}
\end{table}

\paragraph{Remarks}
Two observations make these figures conservative. First, the FP16 baseline in
Eq.~\eqref{eq:size_orig} already halves the storage relative to the FP32 weights produced
by standard training; against an FP32 baseline the ratio in Eq.~\eqref{eq:ratio} doubles,
giving roughly $12\times$ and $28\times$ for the two kernel sizes. Second, the ternary
factors are stored in an 8-bit container only because of runtime data-type limitations; a
bit-packed $2$-bit ternary representation would scale $\rho$ by a further factor of about
$4$, yielding roughly $24\times$ compression for the dominant $3\times3$ kernels. The
guarantee in Proposition~\ref{prop:storage} therefore holds with a comfortable margin in
all practical configurations.

\section{Rank sweep}
\label{app:rank}
\subsection{Setup}
\begin{figure}[htbp]
    \centering
    \includegraphics[width=1\linewidth]{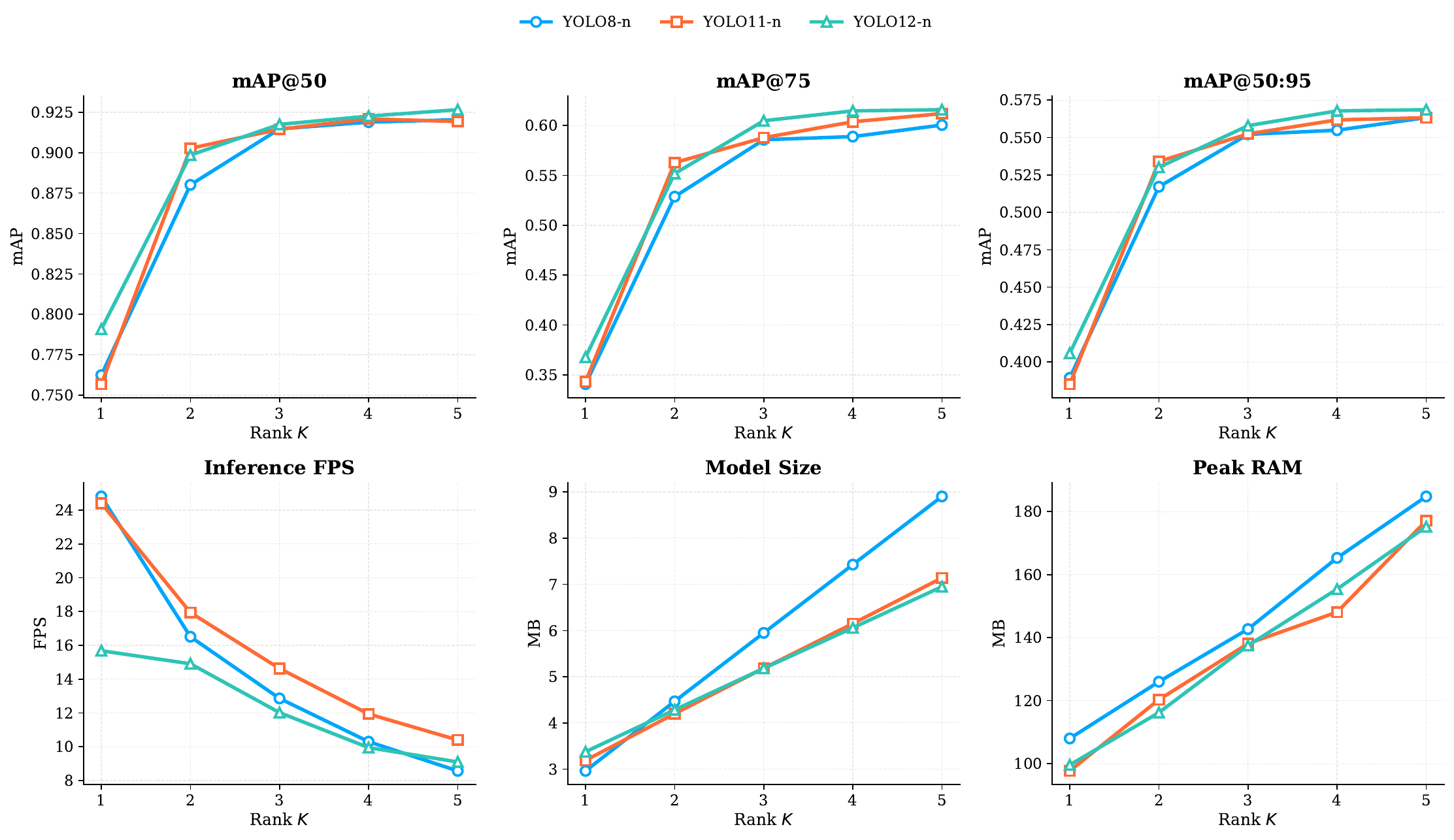}
\caption{Effect of the factorization rank $K$ on accuracy and deployment efficiency across the three YOLO nano detectors. Top row: mAP@50, mAP@75 and mAP@50:95. Bottom row: FPS, model size and peak RAM.}
    \label{fig:rank_summary}
\end{figure}

This study varies the rank $k$ of Eq.~\eqref{eq:decomp} (written $K$ in the tables and figures) over $\{1,2,3,4,5\}$ and keeps every
other setting of Section~\ref{sec:compression} unchanged, so that each detector is
re-factorized and re-distilled from the same teacher under the same schedule. At rank $k$
the factors become $Y\in\{-1,0,1\}^{\mathrm{Out}\times\mathrm{In}\times K_h\times k}$ and
$Z\in\{-1,0,1\}^{k\times K_w}$ and the separable inference path of
Section~\ref{inference_acceleration} generalizes accordingly: the decomposition is a sum of
$k$ rank-one terms, so the layer is evaluated as $k$ successive pairs of ternary
convolutions whose outputs are accumulated before the scaling vector is applied. The dense
kernel is therefore still never materialized at any rank and the reported cost is that of
an actual reconstruction-free execution rather than an estimate. Tables~\ref{tab:accuracy_vector_ablation_K} and~\ref{tab:efficiency_vector_K_nano} report detection accuracy, model footprint, peak memory usage and inference throughput across the three YOLO nano detectors on the HIT-UAV test split and
Fig.~\ref{fig:rank_summary} summarizes the accuracy-efficiency trade-off across ranks.

\subsection{Results}
Accuracy improves substantially from $K=1$ to $K=2$, followed by smaller gains at higher ranks. This trend is consistent across the three nano detectors, although the improvement remains more gradual for mAP@75.

\begin{table}[htbp]
\centering
\caption{Detection accuracy of different YOLO nano backbones under varying low-rank factorization ranks $K$. Each model is reported across three accuracy metrics: $\mathrm{mAP}@50$, $\mathrm{mAP}@75$ and $\mathrm{mAP}@50{:}95$. The $K=1$ setting corresponds to the QDTer models.}
\label{tab:accuracy_vector_ablation_K}

\setlength{\tabcolsep}{12pt}
\renewcommand{\arraystretch}{0.95}
\small

\begin{tabular}{@{}cl|ccccc@{}}
\toprule
\textbf{Model}
&
\textbf{Metric}
&
\textbf{$K=1$}
&
\textbf{$K=2$}
&
\textbf{$K=3$}
&
\textbf{$K=4$}
&
\textbf{$K=5$}
\\
\midrule

\multirow{3}{*}{YOLOv8n}
&
$\mathrm{mAP}@50$
&
0.7624
&
0.8801
&
0.9147
&
0.9189
&
0.9204
\\
&
$\mathrm{mAP}@75$
&
0.3407
&
0.5287
&
0.5858
&
0.5889
&
0.6005
\\
&
$\mathrm{mAP}@50{:}95$
&
0.3894
&
0.5171
&
0.5521
&
0.5549
&
0.5633
\\[3pt]
\midrule

\multirow{3}{*}{YOLOv11n}
&
$\mathrm{mAP}@50$
&
0.7568
&
0.9027
&
0.9145
&
0.9209
&
0.9193
\\
&
$\mathrm{mAP}@75$
&
0.3432
&
0.5628
&
0.5878
&
0.6038
&
0.6120
\\
&
$\mathrm{mAP}@50{:}95$
&
0.3852
&
0.5340
&
0.5524
&
0.5618
&
0.5632
\\[3pt]
\midrule

\multirow{3}{*}{YOLOv12n}
&
$\mathrm{mAP}@50$
&
0.7908
&
0.8985
&
0.9175
&
0.9226
&
0.9266
\\
&
$\mathrm{mAP}@75$
&
0.3677
&
0.5518
&
0.6048
&
0.6147
&
0.6159
\\
&
$\mathrm{mAP}@50{:}95$
&
0.4058
&
0.5301
&
0.5579
&
0.5678
&
0.5686
\\

\bottomrule
\end{tabular}
\end{table}

Accuracy generally improves with increasing $K$ for both mAP@50 and mAP@75, but the improvement is smaller at higher ranks. The gain is generally faster for mAP@50, while mAP@75 continues to benefit from higher ranks more gradually.

\begin{table}[htbp]
\centering
\caption{Model size, peak RAM and inference throughput of different YOLO nano backbones under varying low-rank factorization ranks $K$. Each cell reports model size, peak RAM and inference throughput in three rows, respectively. Size and peak RAM are measured in MB, while FPS denotes the mean inference throughput. Values with $\pm$ denote the standard deviation over three timed repeats. The $K=1$ setting corresponds to the QDTer models.}
\label{tab:efficiency_vector_K_nano}

\setlength{\tabcolsep}{2pt}
\renewcommand{\arraystretch}{1.08}

\resizebox{\linewidth}{!}{%
\begin{tabular}{@{}c|ccccc@{}}
\toprule
\textbf{Model}
&
\textbf{$K=1$}
&
\textbf{$K=2$}
&
\textbf{$K=3$}
&
\textbf{$K=4$}
&
\textbf{$K=5$}
\\
\midrule

YOLOv8n
&
\begin{tabular}{c}
2.963 MB \\
108.0 $\pm$ 0.1 MB \\
\textbf{24.81} $\pm$ 0.31 FPS
\end{tabular}
&
\begin{tabular}{c}
4.469 MB \\
126.0 $\pm$ 0.1 MB \\
16.51 $\pm$ 0.37 FPS
\end{tabular}
&
\begin{tabular}{c}
5.950 MB \\
142.7 $\pm$ 0.1 MB \\
12.86 $\pm$ 0.15 FPS
\end{tabular}
&
\begin{tabular}{c}
7.427 MB \\
165.3 $\pm$ 0.1 MB \\
10.30 $\pm$ 0.06 FPS
\end{tabular}
&
\begin{tabular}{c}
8.902 MB \\
184.8 $\pm$ 0.0 MB \\
8.57 $\pm$ 0.15 FPS
\end{tabular}
\\[5pt]
\midrule
YOLOv11n
&
\begin{tabular}{c}
3.191 MB \\
\textbf{97.7} $\pm$ 0.1 MB \\
\textbf{24.41} $\pm$ 0.30 FPS
\end{tabular}
&
\begin{tabular}{c}
4.202 MB \\
120.3 $\pm$ 0.1 MB \\
17.94 $\pm$ 0.09 FPS
\end{tabular}
&
\begin{tabular}{c}
5.185 MB \\
138.1 $\pm$ 0.1 MB \\
14.63 $\pm$ 0.04 FPS
\end{tabular}
&
\begin{tabular}{c}
6.151 MB \\
148.1 $\pm$ 0.2 MB \\
11.94 $\pm$ 0.20 FPS
\end{tabular}
&
\begin{tabular}{c}
7.140 MB \\
177.1 $\pm$ 0.1 MB \\
10.40 $\pm$ 0.07 FPS
\end{tabular}
\\[5pt]
\midrule
YOLOv12n
&
\begin{tabular}{c}
3.377 MB \\
\textbf{99.6} $\pm$ 0.0 MB \\
\textbf{15.68} $\pm$ 0.77 FPS
\end{tabular}
&
\begin{tabular}{c}
4.285 MB \\
116.2 $\pm$ 0.1 MB \\
14.91 $\pm$ 0.05 FPS
\end{tabular}
&
\begin{tabular}{c}
5.182 MB \\
137.5 $\pm$ 0.1 MB \\
12.02 $\pm$ 0.00 FPS
\end{tabular}
&
\begin{tabular}{c}
6.060 MB \\
155.4 $\pm$ 0.2 MB \\
9.95 $\pm$ 0.22 FPS
\end{tabular}
&
\begin{tabular}{c}
6.949 MB \\
175.2 $\pm$ 0.1 MB \\
9.10 $\pm$ 0.13 FPS
\end{tabular}
\\

\bottomrule
\end{tabular}%
}
\end{table}

Model size and peak memory increase with $K$, while inference throughput decreases consistently across all three backbones. This trade-off becomes more pronounced at higher ranks, where the additional accuracy gains are relatively small.

Overall, $K=1$ provides the smallest and fastest models, while higher ranks improve accuracy at the cost of larger models and lower throughput. Thus, the choice of $K$ provides a simple trade-off between detection accuracy and deployment efficiency.
\FloatBarrier

\section{\texorpdfstring{$\tau$}{Threshold} sweep}
\label{app:tau}
\subsection{Setup}
This study varies the ternarization threshold $\tau$ of Eq.~\eqref{eq:ste_tern} over
$\{0.1,0.3,0.5,0.8\}$ at fixed rank $K=1$ and keeps every other
setting of Section~\ref{sec:compression} unchanged, so that each detector is re-factorized and
re-distilled from the same teacher under the same schedule.
\subsection{Results}
\begin{figure}[htbp]
    \centering
    \includegraphics[width=1\linewidth]{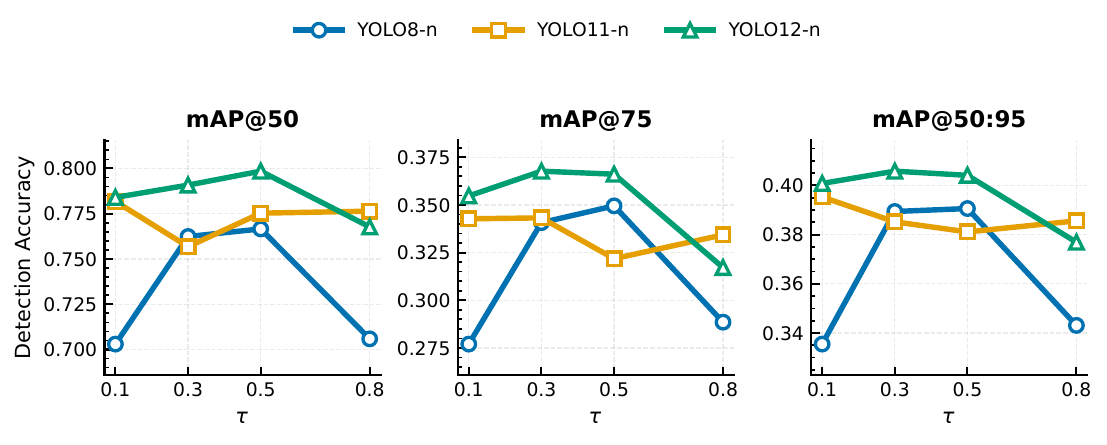}
    \caption{Detection accuracy against the ternarization threshold $\tau$ for the three
    nano detectors. From left to right: mAP@50, mAP@75 and mAP@50:95.}
    \label{fig:tau_summary}
\end{figure}

Table~\ref{tab:accuracy_vector_ablation_tau} and Fig.~\ref{fig:tau_summary} report the results. Overall, accuracy varies moderately with $\tau$, with $\tau=0.3$ and $\tau=0.5$ providing relatively stable performance across the three detectors. The main exceptions are $\tau=0.1$ for YOLOv8n and $\tau=0.8$ for YOLOv8n and YOLOv12n, which cause a noticeable accuracy drop.

\begin{table}[htbp]
\centering
\caption{Detection accuracy of different YOLO nano backbones under varying threshold values $\tau$. Each model is reported across three accuracy metrics: $\mathrm{mAP}@50$, $\mathrm{mAP}@75$ and $\mathrm{mAP}@50{:}95$.}
\label{tab:accuracy_vector_ablation_tau}

\setlength{\tabcolsep}{12pt}
\renewcommand{\arraystretch}{0.95}
\small

\begin{tabular}{@{}cl|cccc@{}}
\toprule
\textbf{Model}
&
\textbf{Metric}
&
\textbf{$\tau=0.1$}
&
\textbf{$\tau=0.3$}
&
\textbf{$\tau=0.5$}
&
\textbf{$\tau=0.8$}
\\
\midrule

\multirow{3}{*}{YOLOv8n}
&
$\mathrm{mAP}@50$
&
0.7030
&
0.7624
&
0.7666
&
0.7059
\\
&
$\mathrm{mAP}@75$
&
0.2770
&
0.3407
&
0.3495
&
0.2885
\\
&
$\mathrm{mAP}@50{:}95$
&
0.3355
&
0.3894
&
0.3906
&
0.3431
\\[3pt]
\midrule

\multirow{3}{*}{YOLOv11n}
&
$\mathrm{mAP}@50$
&
0.7818
&
0.7568
&
0.7753
&
0.7764
\\
&
$\mathrm{mAP}@75$
&
0.3427
&
0.3432
&
0.3218
&
0.3343
\\
&
$\mathrm{mAP}@50{:}95$
&
0.3953
&
0.3852
&
0.3811
&
0.3856
\\[3pt]
\midrule

\multirow{3}{*}{YOLOv12n}
&
$\mathrm{mAP}@50$
&
0.7840
&
0.7908
&
0.7985
&
0.7677
\\
&
$\mathrm{mAP}@75$
&
0.3547
&
0.3677
&
0.3661
&
0.3171
\\
&
$\mathrm{mAP}@50{:}95$
&
0.4008
&
0.4058
&
0.4041
&
0.3769
\\

\bottomrule
\end{tabular}
\end{table}
At $\tau=0.1$, YOLOv8n shows a clear drop in accuracy, with mAP@50 decreasing from $0.7666$ at $\tau=0.5$ to $0.7030$. In contrast, YOLOv11n performs best at $\tau=0.1$, achieving its highest mAP@50 of $0.7818$.
At the high end, $\tau=0.8$ leaves YOLOv11n within $0.010$ mAP@50 of its best, but reduces
YOLOv12n more noticeably, from $0.7985$ at $\tau=0.5$ to $0.7677$ at $\tau=0.8$ in
mAP@50, from $0.3661$ to $0.3171$ in mAP@75 and from $0.4041$ to $0.3769$ in
mAP@50:95. The largest changes in the table occur for YOLOv8n, whose mAP@75 falls from $0.3495$ at
$\tau=0.5$ to $0.2770$ at $\tau=0.1$. Across the three detectors, $\tau=0.3$
stays within $0.025$ mAP@50 of each model's own optimum, which is why it is used
throughout.

\section{Larger-scale YOLO variants and PTQ baselines}
\label{sec:lx_scale}
The main experiments target the nano operating point used onboard. This appendix reports the same QDTer recipe on the L/X variants of YOLOv8, YOLOv11 and YOLOv12, which have higher parameter redundancy, together with a weight-only comparison against representative INT4/INT8 PTQ methods. These results are supporting evidence that the method still compresses larger detectors; they are not the deployable companion-computer configuration.

\subsection{HIT-UAV L/X footprint}
\label{sec:hituav_lx}
Table~\ref{tab:hituav_lx_footprint} compares full-precision teachers with QDTer on the L/X variants. Serialized model size drops on every detector, with the largest reduction on YOLOv8X ($130.4\!\to\!39.8$\,MB, $3.3\times$). Accuracy retention at mAP@50 ranges from $86.1\%$ on YOLOv8L to $95.0\%$ on YOLOv12X. These L/X mAP values are the references reused in the PTQ comparison below.

\begin{table}[t]
\centering
\caption{HIT-UAV (L/X). Serialized model size and detection accuracy of the full-precision teacher and QDTer.}
\label{tab:hituav_lx_footprint}
\small
\setlength{\tabcolsep}{4pt}
\renewcommand{\arraystretch}{1.05}
\begin{tabular}{@{}llcccc@{}}
\toprule
\textbf{Model}
& \textbf{Type}
& \textbf{Size (MB)}
& \textbf{mAP@50}
& \textbf{mAP@75}
& \textbf{mAP@50:95} \\
\midrule
YOLOv8L  & Teacher & 83.6  & 0.9295 & 0.6777 & 0.6084 \\
YOLOv8L  & QDTer   & \textbf{25.7} & 0.8006 & 0.4014 & 0.4291 \\
\midrule
YOLOv8X  & Teacher & 130.4 & 0.9315 & 0.6932 & 0.6155 \\
YOLOv8X  & QDTer   & \textbf{39.8} & 0.8323 & 0.4652 & 0.4632 \\
\midrule
YOLOv11L & Teacher & 48.8  & 0.9350 & 0.6981 & 0.6180 \\
YOLOv11L & QDTer   & \textbf{24.0} & 0.8729 & 0.5074 & 0.5031 \\
\midrule
YOLOv11X & Teacher & 109.1 & 0.9340 & 0.6904 & 0.6165 \\
YOLOv11X & QDTer   & \textbf{53.0} & 0.8788 & 0.5302 & 0.5133 \\
\midrule
YOLOv12L & Teacher & 51.1  & 0.9318 & 0.6939 & 0.6173 \\
YOLOv12L & QDTer   & \textbf{29.6} & 0.8833 & 0.5344 & 0.5198 \\
\midrule
YOLOv12X & Teacher & 113.6 & 0.9336 & 0.6972 & 0.6201 \\
YOLOv12X & QDTer   & \textbf{65.4} & 0.8865 & 0.5336 & 0.5203 \\
\bottomrule
\end{tabular}
\end{table}

\subsection{PTQ baselines on L/X}
\label{model_training_experiment}
In this experiment, we compare QDTer with three PTQ methods: AdaRound~\cite{nagel2020up}, BRECQ~\cite{li2021brecq} and
QDrop~\cite{wei2022qdrop}. All methods share the same weight-only setting: weights are quantized
symmetrically with per-output-channel scales, while activations are retained in FP16.
The three baselines are calibrated on the same six detectors at 4-bit and 8-bit weight
precision and are produced with a single implementation, MQBench~\cite{MQBench}, under a
common backend configuration.
We use 18,000 reconstruction iterations and the first 128 images from the validation
split for calibration. The images are resized to $640\times640$ with a batch size of 8. QDTer uses 8-bit quantization for the remaining full-precision layers.
Unlike the three baselines, its factorization and weight quantizer require no calibration images, although the distillation stage does use the labelled training set. The uniform quantizer is applied only to the non-factorized layers. We consider two deployment configurations of QDTer,
$\mathrm{QDTer}_{\mathrm{ter}+\mathrm{FP16}}$ and $\mathrm{QDTer}_{\mathrm{ter}+\mathrm{INT8}}$,
in which the convolution weights left in floating point after factorization are kept in
FP16 and quantized to 8 bits, respectively. In both configurations the ternary factors
$Y$ and $Z$ are mapped with the identity transform ($s=1$), so that their codes remain
exactly $\{-1,0,1\}$ and are the only tensors stored as integers in the first configuration, while the per-channel
scales $h$, the biases and the BatchNorm parameters are retained in FP16. In the second configuration the quantizer is symmetric and per output channel, with $s_o=\max_i|W_{o,i}|/(2^{b-1}-1)$ and $b=8$. It is applied to the remaining $1\times1$ convolutions, including the DFL projection, since MQBench quantizes this layer as well, which keeps the comparison fair. The parameters retained in FP16 then account for less than
$1\%$ of the total, so that $99.1$--$99.7\%$ of all parameters across the six detectors are stored at 8 bits or fewer. Activations are kept in floating point in both cases and all methods are evaluated on the same held-out test split.

Tables~\ref{tab:ptq_vs_qdter} and~\ref{tab:ptq_vs_qdter_map75} report the results. At 8 bits, all three MQBench methods achieve mAP@50 within 0.005 of the teacher on every detector. In contrast, the 4-bit setting leads to a substantial performance drop, with mAP@50 retention ranging from $33.5\%$ to $59.3\%$ of the teacher.

\begin{table}[htbp]
\centering
\caption{Detection accuracy (mAP@50) of representative INT4 and INT8 PTQ methods and the
proposed QDTer across the YOLOv8/11/12 (L/X) families. Teacher and QDTer rows follow the
HIT-UAV L/X values of Table~\ref{tab:hituav_lx_footprint}; the proposed method is shown in bold.}
\label{tab:ptq_vs_qdter}
\small
\setlength{\tabcolsep}{2pt}
\resizebox{\linewidth}{!}{%
\begin{tabular}{ll cccccc}
\toprule
Precision & Method & YOLOv8L & YOLOv8X & YOLOv11L & YOLOv11X & YOLOv12L & YOLOv12X \\
\midrule
FP16 & Teacher & 0.9295 & 0.9315 & 0.9350 & 0.9340 & 0.9318 & 0.9336 \\
\midrule
\multirow{3}{*}{W4\textbackslash FP16}
 & AdaRound & 0.5511 & 0.3926 & 0.3716 & 0.3736 & 0.4143 & 0.3852 \\
 & BRECQ    & 0.3621 & 0.3965 & 0.4760 & 0.3553 & 0.3769 & 0.3775 \\
 & QDrop    & 0.3849 & 0.3122 & 0.4945 & 0.4049 & 0.5037 & 0.4016 \\
\midrule
\multirow{3}{*}{W8\textbackslash FP16}
 & AdaRound & 0.9278 & 0.9268 & 0.9339 & 0.9354 & 0.9345 & 0.9314 \\
 & BRECQ    & 0.9275 & 0.9308 & 0.9330 & 0.9354 & 0.9342 & 0.9315 \\
 & QDrop    & 0.9311 & 0.9315 & 0.9318 & 0.9357 & 0.9292 & 0.9309 \\
\midrule
\hyperlink{precision-notation}{$(W_{\mathrm{ter}}+\mathrm{W}_{\mathrm{FP16}})\backslash\mathrm{FP16}$} & \textbf{QDTer} & 0.8006   & 0.8323 & 0.8729
 & 0.8788  & 0.8833 & 0.8865  \\

\midrule
\hyperlink{precision-notation}{$(W_{\mathrm{ter}}+\mathrm{W8})\backslash\mathrm{FP16}$} & \textbf{QDTer} & 0.7970   & 0.8297 & 0.8696
 & 0.8760  & 0.8794 & 0.8835  \\

\bottomrule
\end{tabular}
}
\end{table}

QDTer occupies the interval that 4-bit PTQ fails to reach, at a lower bit-width. A ternary
factor carries roughly $1.58$ bits, yet QDTer retains $86.1\%$ to $95.0\%$ of the teacher
mAP@50 and exceeds the best 4-bit baseline of each detector by $0.25$ to $0.48$ mAP@50. The
margin is smallest on YOLOv8L, the one case where a 4-bit method reaches $0.55$, and
largest on YOLOv12X, where the best baseline stops at $0.40$. Quantizing weights on a
fixed uniform grid and factorizing them into learned ternary structure are therefore not
equivalent uses of the same bit budget: the second recovers substantially more accuracy
from fewer bits per weight.

\begin{table}[htbp]
\centering
\caption{Detection accuracy (mAP@75) of representative INT4 and INT8 PTQ methods and the
proposed QDTer across the YOLOv8/11/12 (L/X) families. The full-precision teacher is an
upper reference. QDTer rows follow the HIT-UAV L/X values of
Table~\ref{tab:hituav_lx_footprint} and are shown in bold as the proposed method.}
\label{tab:ptq_vs_qdter_map75}
\small
\setlength{\tabcolsep}{1pt}
\resizebox{\linewidth}{!}{%
\begin{tabular}{ll cccccc}
\toprule
Precision & Method & YOLOv8L & YOLOv8X & YOLOv11L & YOLOv11X & YOLOv12L & YOLOv12X \\
\midrule
FP16 & Teacher & 0.6777 & 0.6932 & 0.6981 & 0.6904 & 0.6939 & 0.6972 \\
\midrule
\multirow{3}{*}{W4\textbackslash FP16}
 & AdaRound & 0.1704 & 0.1609 & 0.1309 & 0.0942 & 0.1447 & 0.1021 \\
 & BRECQ    & 0.1761 & 0.1095 & 0.1485 & 0.1180 & 0.1564 & 0.1439 \\
 & QDrop    & 0.1287 & 0.1149 & 0.2042 & 0.1057 & 0.1534 & 0.1517 \\
\midrule
\multirow{3}{*}{W8\textbackslash FP16}
 & AdaRound & 0.6637 & 0.6632 & 0.6878 & 0.6788 & 0.6845 & 0.6757 \\
 & BRECQ    & 0.6603 & 0.6787 & 0.6827 & 0.6784 & 0.6901 & 0.6759 \\
 & QDrop    & 0.6711 & 0.6756 & 0.6737 & 0.6757 & 0.6716 & 0.6712 \\
\midrule
\hyperlink{precision-notation}{$(W_{\mathrm{ter}}+\mathrm{W}_{\mathrm{FP16}})\backslash\mathrm{FP16}$} & \textbf{QDTer} & 0.4014 & 0.4652 &
0.5074 & 0.5302 &
0.5344   & 0.5336  \\
\midrule
\hyperlink{precision-notation}{$(W_{\mathrm{ter}}+\mathrm{W8})\backslash\mathrm{FP16}$} & \textbf{QDTer} & 0.4049   & 0.4615 & 0.4981
 & 0.5166  & 0.5259 & 0.5289  \\

\bottomrule
\end{tabular}
}
\end{table}

The parameter composition in Table~\ref{tab:parameter_composition} explains where the two
families of methods differ. The three PTQ baselines keep the original network and change
only the format of the weights, so their totals are fixed by the architecture and are
identical across the three methods. QDTer replaces the factorized layers, so it changes
the totals as well. It stores between $34\%$ and $56\%$ fewer parameters than the
baselines and the reduction follows the model family rather than the model size: $56\%$
on YOLOv8, $42\%$ on YOLOv11 and $35\%$ on YOLOv12, with the L and X variants of one family
agreeing to within $0.1$ points.

The split between ternary and non-ternary parameters follows the same order. Ternary
factors hold $63\%$ of the QDTer parameters on YOLOv8, $36\%$ on YOLOv11 and $26\%$ on
YOLOv12. The relative mAP@50 increases from $86.1\%$ on YOLOv8L to $95.0\%$ on YOLOv12X and this order is consistent across all six detectors. However, the higher relative accuracy of the later model families does not mean that the decomposition works better for them. YOLOv11 and YOLOv12 have more weights in layers that QDTer leaves unchanged, which results in a smaller ternary share. YOLOv8 uses the decomposition more widely and shows the largest accuracy drop.

The two QDTer settings differ only in the format of the untouched parameters. Moving them
from FP16 to INT8 leaves the ternary count unchanged and costs at most $0.004$ mAP@50, so
the second setting is the one to use in practice. Neither INT4 nor ternary values are stored natively on common hardware, so
the two formats sit in wider containers and the totals in
Table~\ref{tab:parameter_composition} count parameters rather than storage. QDTer and the INT4 baselines are compared on the same networks and the differences in Tables~\ref{tab:ptq_vs_qdter} and~\ref{tab:ptq_vs_qdter_map75} reflect their differences in detection accuracy.

The mAP@75 tables separate the methods more clearly. At 8 bits, none of the methods reaches the teacher and the relative loss grows to $0.5\%$--$4.3\%$, against at most
$0.5\%$ at mAP@50. This shows that uniform quantization causes a larger degradation at the stricter mAP@75 threshold than at mAP@50. The effect becomes much stronger at 4 bits. Retention falls to
$13.6\%$--$29.3\%$ and four of the eighteen configurations stay below $0.11$ mAP@75, so
the remaining boxes are too loose to be useful. QDTer keeps $59.2\%$--$77.0\%$ at the same
threshold, which is $2.3$ to $4.5$ times the best 4-bit baseline of the matching detector.

\begin{table}[htbp]
\centering
\caption{Parameter composition of quantized YOLO models using different PTQ methods. Values are reported in millions (M).}
\label{tab:parameter_composition}
\scriptsize
\setlength{\tabcolsep}{4pt}
\begin{tabular}{llcrrrrr}
\toprule
Model & Method & Prec. & Ternary (M) & INT4 (M) & INT8 (M) & FP16 (M) & Total (M) \\
\midrule

\multirow{8}{*}{YOLOv8L}
& \multirow{2}{*}{AdaRound}
& W8\textbackslash FP16 & 0.00 & 0.00 & 43.59 & 0.07 & 43.66 \\
& & W4\textbackslash FP16 & 0.00 & 43.59 & 0.00 & 0.07 & 43.66 \\
& \multirow{2}{*}{BRECQ}
& W8\textbackslash FP16 & 0.00 & 0.00 & 43.59 & 0.07 & 43.66 \\
& & W4\textbackslash FP16 & 0.00 & 43.59 & 0.00 & 0.07 & 43.66 \\
& \multirow{2}{*}{QDrop}
& W8\textbackslash FP16 & 0.00 & 0.00 & 43.59 & 0.07 & 43.66 \\
& & W4\textbackslash FP16 & 0.00 & 43.59 & 0.00 & 0.07 & 43.66 \\
& QDTer
& \hyperlink{precision-notation}{$(W_{\mathrm{ter}}+\mathrm{W}_{\mathrm{FP16}})\backslash \mathrm{FP16}$}
& 12.18 & 0.00 & 0.00 & 7.12 & 19.29 \\
& QDTer
& \hyperlink{precision-notation}{$(W_{\mathrm{ter}}+\mathrm{W8})\backslash \mathrm{FP16}$}
& 12.18 & 0.00 & 7.05 & 0.07 & 19.30 \\
\midrule

\multirow{8}{*}{YOLOv8X}
& \multirow{2}{*}{AdaRound}
& W8\textbackslash FP16 & 0.00 & 0.00 & 68.10 & 0.09 & 68.19 \\
& & W4\textbackslash FP16 & 0.00 & 68.10 & 0.00 & 0.09 & 68.19 \\
& \multirow{2}{*}{BRECQ}
& W8\textbackslash FP16 & 0.00 & 0.00 & 68.10 & 0.09 & 68.19 \\
& & W4\textbackslash FP16 & 0.00 & 68.10 & 0.00 & 0.09 & 68.19 \\
& \multirow{2}{*}{QDrop}
& W8\textbackslash FP16 & 0.00 & 0.00 & 68.10 & 0.09 & 68.19 \\
& & W4\textbackslash FP16 & 0.00 & 68.10 & 0.00 & 0.09 & 68.19 \\
& QDTer
& \hyperlink{precision-notation}{$(W_{\mathrm{ter}}+\mathrm{W}_{\mathrm{FP16}})\backslash \mathrm{FP16}$}
& 19.03 & 0.00 & 0.00 & 11.09 & 30.12 \\
& QDTer
& \hyperlink{precision-notation}{$(W_{\mathrm{ter}}+\mathrm{W8})\backslash \mathrm{FP16}$}
& 19.03 & 0.00 & 11.02 & 0.09 & 30.13 \\
\midrule

\multirow{8}{*}{YOLOv11L}
& \multirow{2}{*}{AdaRound}
& W8\textbackslash FP16 & 0.00 & 0.00 & 25.25 & 0.09 & 25.35 \\
& & W4\textbackslash FP16 & 0.00 & 25.25 & 0.00 & 0.09 & 25.35 \\
& \multirow{2}{*}{BRECQ}
& W8\textbackslash FP16 & 0.00 & 0.00 & 25.25 & 0.09 & 25.35 \\
& & W4\textbackslash FP16 & 0.00 & 25.25 & 0.00 & 0.09 & 25.35 \\
& \multirow{2}{*}{QDrop}
& W8\textbackslash FP16 & 0.00 & 0.00 & 25.25 & 0.09 & 25.35 \\
& & W4\textbackslash FP16 & 0.00 & 25.25 & 0.00 & 0.09 & 25.35 \\
& QDTer
& \hyperlink{precision-notation}{$(W_{\mathrm{ter}}+\mathrm{W}_{\mathrm{FP16}})\backslash \mathrm{FP16}$}
& 5.26 & 0.00 & 0.00 & 9.56 & 14.82 \\
& QDTer
& \hyperlink{precision-notation}{$(W_{\mathrm{ter}}+\mathrm{W8})\backslash \mathrm{FP16}$}
& 5.26 & 0.00 & 9.49 & 0.09 & 14.84 \\
\midrule

\multirow{8}{*}{YOLOv11X}
& \multirow{2}{*}{AdaRound}
& W8\textbackslash FP16 & 0.00 & 0.00 & 56.79 & 0.14 & 56.93 \\
& & W4\textbackslash FP16 & 0.00 & 56.79 & 0.00 & 0.14 & 56.93 \\
& \multirow{2}{*}{BRECQ}
& W8\textbackslash FP16 & 0.00 & 0.00 & 56.79 & 0.14 & 56.93 \\
& & W4\textbackslash FP16 & 0.00 & 56.79 & 0.00 & 0.14 & 56.93 \\
& \multirow{2}{*}{QDrop}
& W8\textbackslash FP16 & 0.00 & 0.00 & 56.79 & 0.14 & 56.93 \\
& & W4\textbackslash FP16 & 0.00 & 56.79 & 0.00 & 0.14 & 56.93 \\
& QDTer
& \hyperlink{precision-notation}{$(W_{\mathrm{ter}}+\mathrm{W}_{\mathrm{FP16}})\backslash \mathrm{FP16}$}
& 11.82 & 0.00 & 0.00 & 21.44 & 33.26 \\
& QDTer
& \hyperlink{precision-notation}{$(W_{\mathrm{ter}}+\mathrm{W8})\backslash \mathrm{FP16}$}
& 11.82 & 0.00 & 21.33 & 0.14 & 33.29 \\
\midrule

\multirow{8}{*}{YOLOv12L}
& \multirow{2}{*}{AdaRound}
& W8\textbackslash FP16 & 0.00 & 0.00 & 26.29 & 0.15 & 26.44 \\
& & W4\textbackslash FP16 & 0.00 & 26.29 & 0.00 & 0.15 & 26.44 \\
& \multirow{2}{*}{BRECQ}
& W8\textbackslash FP16 & 0.00 & 0.00 & 26.29 & 0.15 & 26.44 \\
& & W4\textbackslash FP16 & 0.00 & 26.29 & 0.00 & 0.15 & 26.44 \\
& \multirow{2}{*}{QDrop}
& W8\textbackslash FP16 & 0.00 & 0.00 & 26.29 & 0.15 & 26.44 \\
& & W4\textbackslash FP16 & 0.00 & 26.29 & 0.00 & 0.15 & 26.44 \\
& QDTer
& \hyperlink{precision-notation}{$(W_{\mathrm{ter}}+\mathrm{W}_{\mathrm{FP16}})\backslash \mathrm{FP16}$}
& 4.50 & 0.00 & 0.00 & 12.80 & 17.30 \\
& QDTer
& \hyperlink{precision-notation}{$(W_{\mathrm{ter}}+\mathrm{W8})\backslash \mathrm{FP16}$}
& 4.50 & 0.00 & 12.69 & 0.15 & 17.34 \\
\midrule

\multirow{8}{*}{YOLOv12X}
& \multirow{2}{*}{AdaRound}
& W8\textbackslash FP16 & 0.00 & 0.00 & 58.97 & 0.23 & 59.20 \\
& & W4\textbackslash FP16 & 0.00 & 58.97 & 0.00 & 0.23 & 59.20 \\
& \multirow{2}{*}{BRECQ}
& W8\textbackslash FP16 & 0.00 & 0.00 & 58.97 & 0.23 & 59.20 \\
& & W4\textbackslash FP16 & 0.00 & 58.97 & 0.00 & 0.23 & 59.20 \\
& \multirow{2}{*}{QDrop}
& W8\textbackslash FP16 & 0.00 & 0.00 & 58.97 & 0.23 & 59.20 \\
& & W4\textbackslash FP16 & 0.00 & 58.97 & 0.00 & 0.23 & 59.20 \\
& QDTer
& \hyperlink{precision-notation}{$(W_{\mathrm{ter}}+\mathrm{W}_{\mathrm{FP16}})\backslash \mathrm{FP16}$}
& 10.09 & 0.00 & 0.00 & 28.70 & 38.79 \\
& QDTer
& \hyperlink{precision-notation}{$(W_{\mathrm{ter}}+\mathrm{W8})\backslash \mathrm{FP16}$}
& 10.09 & 0.00 & 28.53 & 0.23 & 38.85 \\

\bottomrule
\end{tabular}
\end{table}

\section{VisDrone details}
\label{sec:Visdrone_Workstation}
\subsection{Setup}
This appendix reports the VisDrone counterpart of the HIT-UAV L/X footprint study in~\ref{sec:hituav_lx}. The models are fine-tuned from COCO-pretrained weights and accuracy is reported over all ten categories. The compression and distillation protocol matches Section~\ref{sec:experiments}.

\subsection{Results}
\begin{table}[htbp]
\centering
\caption{VisDrone (L/X). Serialized model size and detection accuracy of the full-precision teacher vs.\ QDTer.}
\label{tab:accuracy_comparison_visdrone}
\resizebox{\columnwidth}{!}{
\begin{tabular}{lcccccc}
\toprule
Metric & YOLOv11L & YOLOv11X & YOLOv12L & YOLOv12X & YOLOv8L & YOLOv8X \\
\midrule
\multicolumn{7}{c}{\textbf{Full-precision (teacher)}}\\
\midrule
Size (MB) & 48.9 & 109.1 & 51.1 & 113.6 & 83.6 & 130.4 \\
mAP@50 & 0.3742 & 0.3798 & 0.3728 & 0.3844 & 0.3595 & 0.3693 \\
mAP@75 & 0.2283 & 0.2377 & 0.2276 & 0.2389 & 0.2203 & 0.2307 \\
mAP@50:95 & 0.2228 & 0.2300 & 0.2226 & 0.2322 & 0.2142 & 0.2240 \\
\midrule
\multicolumn{7}{c}{\textbf{QDTer}}\\
\midrule
Size (MB) & \textbf{24.1} & \textbf{53.1} & \textbf{29.7} & \textbf{65.5} & \textbf{25.7} & \textbf{39.9} \\
mAP@50 & 0.2248 & 0.2229 & 0.2204 & 0.2276 & 0.1795 & 0.1810 \\
mAP@75 & 0.1104 & 0.1108 & 0.1080 & 0.1148 & 0.0813 & 0.0824 \\
mAP@50:95 & 0.1174 & 0.1172 & 0.1146 & 0.1212 & 0.0900 & 0.0908 \\
\bottomrule
\end{tabular}
}
\end{table}

Table~\ref{tab:accuracy_comparison_visdrone} is the VisDrone counterpart of Table~\ref{tab:hituav_lx_footprint}. Size reductions follow the same architecture ordering, with YOLOv8X again near a $3.3\times$ size cut ($130.4\!\to\!39.9$\,MB). Accuracy retention is lower than on HIT-UAV: $58.7\%$ to $60.1\%$ of teacher mAP@50 for YOLOv11 and YOLOv12 and $49\%$ to $50\%$ for YOLOv8. Since size depends on the architecture rather than the data, the gap between the two benchmarks isolates task difficulty: the HIT-UAV teachers reach about $0.93$ mAP@50 or higher on three thermal categories and leave substantial representational slack, whereas the VisDrone teachers reach only $0.36$ to $0.38$ mAP@50 on ten categories of small visible-spectrum objects and leave little.

\section{Other architectures}
\label{app:other_arch}

\subsection{Setup}
The transfer study applies the same QDTer pipeline as the main experiments to two
detectors from a different architecture family, FCOS and RetinaNet~v2, both with a
ResNet-50 backbone and a feature pyramid network. The factorization rank, distillation
objective, optimization schedule and hyperparameters are identical to the main
experiments. Only the interfaces required by the host framework are re-implemented, so the
study measures the transferability of the method rather than the effect of architecture-specific tuning.

The experiments use the VisDrone-2019 benchmark in COCO format, with $6{,}471$ training
images and $1{,}610$ \texttt{test-dev} images over $10$ object categories. Training images
without annotations are removed and the test split is used unmodified. Both teachers are
obtained by fine-tuning COCO-pretrained models for $300$ epochs with SGD under the standard
step learning-rate schedule, after replacing the classification head with a
VisDrone-specific predictor. QDTer is then applied to every convolution whose kernel is
larger than $1\times1$, excluding the distribution-projection layer (\texttt{dfl}); all
$1\times1$ convolutions remain in full precision. During distillation the ternary factors
are fixed and only the scaling parameters, convolution biases and remaining
full-precision parameters are updated under the same composite objective used throughout
the paper. The relation loss is computed on the feature pyramid outputs, which provide the
same multi-scale representation used in the YOLO-based experiments and the task loss is
the detector's native training objective. No hyperparameter is re-tuned for the new
architectures.

\subsection{Results}
Table~\ref{tab:fcos_retinanet} reports the transfer of QDTer to FCOS and RetinaNet~v2 on
VisDrone. The compression behaviour is consistent with the YOLO experiments. QDTer reduces
model size from $244.5$ to $73.1$~MB on FCOS, a $3.3\times$ reduction and from $278.3$ to
$75.4$~MB on RetinaNet, a $3.7\times$ reduction.

The accuracy cost is larger on these detectors than on the YOLO backbones. On FCOS mAP@50
drops from $0.2542$ to $0.1814$ and on RetinaNet from $0.2798$ to $0.1730$; the stricter
metrics fall in proportion, with mAP@50:95 decreasing from $0.1434$ to $0.0999$ on FCOS and
from $0.1608$ to $0.0931$ on RetinaNet. In relative terms, QDTer retains about $71\%$ of the
teacher's mAP@50 on FCOS and about $62\%$ on RetinaNet.
\begin{table}[htbp]
\centering
\caption{Detection accuracy and serialized model size of the full-precision teacher and the
proposed QDTer on FCOS and RetinaNet.}
\label{tab:fcos_retinanet}
\resizebox{\columnwidth}{!}{
\begin{tabular}{llcccc}
\toprule
Model & Method & Size (MB) & mAP@50 & mAP@75 & mAP@50:95 \\
\midrule
\multirow{2}{*}{FCOS-ResNet50-FPN}
& Teacher & 244.5 & 0.2542 & 0.1464 & 0.1434 \\
& \textbf{QDTer} & 73.1 & 0.1814 & 0.0993 & 0.0999 \\
\midrule
\multirow{2}{*}{RetinaNet-ResNet50-FPN-v2}
& Teacher & 278.3 & 0.2798 & 0.1654 & 0.1608 \\
& \textbf{QDTer} & 75.4 & 0.1730 & 0.0915 & 0.0931 \\
\bottomrule
\end{tabular}}
\end{table}
Despite the larger accuracy degradation, the compression behaviour remains consistent across both detectors, with comparable reductions in model size obtained under the same optimization configuration.

\end{document}